\PassOptionsToPackage{table}{xcolor}
\documentclass[titlefont=academicround,logoposition=abstract]{team_template}

\usepackage{marvosym}

\usepackage{amsmath,amsfonts,bm}

\def\eqref#1{equation~\ref{#1}}
\def\1{\bm{1}}

\DeclareMathAlphabet{\mathsfit}{\encodingdefault}{\sfdefault}{m}{sl}
\SetMathAlphabet{\mathsfit}{bold}{\encodingdefault}{\sfdefault}{bx}{n}

\usepackage{amsmath,amssymb,mathtools}
\usepackage{enumitem}
\usepackage{comment}
\usepackage{booktabs}
\usepackage{multirow}
\usepackage{makecell}
\usepackage{tabularx}
\usepackage{graphicx}
\usepackage{float}
\usepackage{xcolor}
\usepackage{colortbl}
\usepackage{xspace}
\usepackage{microtype}
\usepackage{tikz}
\usetikzlibrary{arrows.meta,backgrounds,calc,fit,positioning,shapes.geometric}
\definecolor{ink}{HTML}{243447}
\definecolor{accentblue}{HTML}{3577B8}
\definecolor{accentorange}{HTML}{E58A32}
\definecolor{accentgreen}{HTML}{2D9A77}
\definecolor{accentpurple}{HTML}{7656A8}
\definecolor{accentred}{HTML}{B94A48}

\newcommand{\method}{NeuRobot\xspace}
\newcommand{\coloredmethod}{\textcolor[HTML]{6083b0}{Neu}\textcolor[HTML]{755ca6}{Robot}\xspace}
\newcommand{\verifieronly}{\method-Verifier\xspace}

\newcommand{\uncertain}{\textsc{uncertain}\xspace}

\newcommand{\methodlogofile}{prism-uploads/neurobot_logo.png}
\setteamlogofile{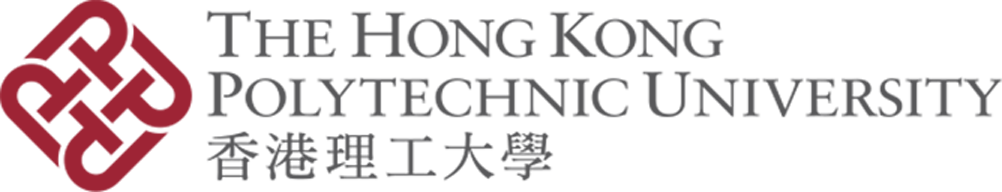}
\newcommand{\papertitle}{\coloredmethod: Self-Discovery-Driven Policy Evolution for Robot Manipulation with a Fully Autonomous Practice Loop}
\title{%
  \setlength{\lineskiplimit}{0.65ex}\setlength{\lineskip}{0.65ex}%
  \raisebox{-1.05ex}{\includegraphics[height=3.5ex]{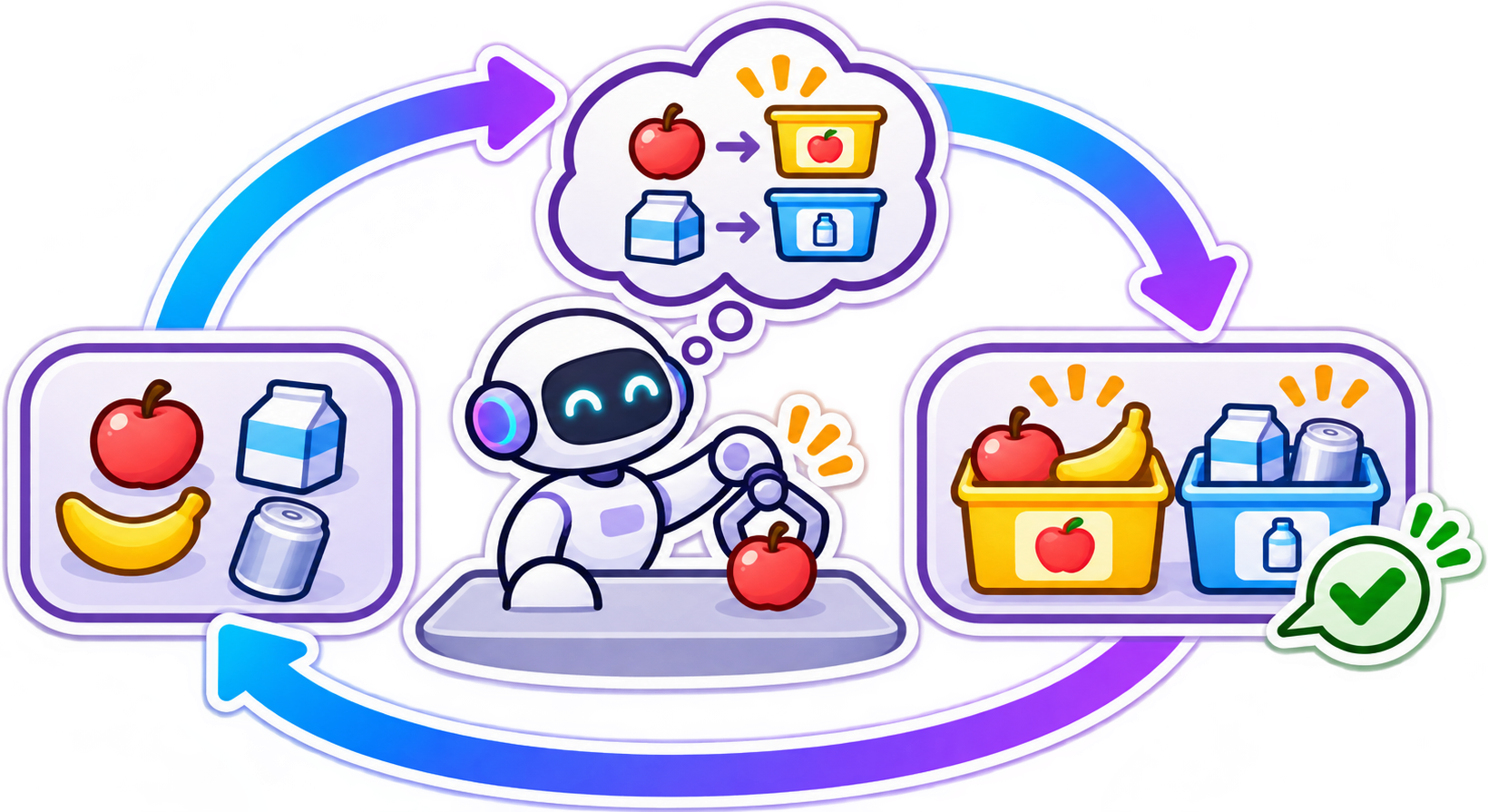}}\nobreak\hspace{0.25em}\papertitle}
\author[1,\diamondsuit]{Huaiyuan~Xu}
\author[1,\diamondsuit,\text{\Letter}]{Junliang~Chen}
\author[2]{Yixiong~Jing}
\author[4]{Hao~LU}
\author[5]{Sixu~Lin}
\author[6]{Xuebin~Sun}
\author[1]{Yi~Wang}
\author[2,3]{Brian~Sheil}
\author[2,3]{Guangming~Wang}
\author[1,\text{\Letter}]{Lap-Pui~Chau}
\affiliation[1]{\mbox{Hong Kong Polytechnic University}}
\affiliation[2]{\mbox{University of Cambridge}}
\affiliation[3]{\mbox{University of Galway}}
\affiliation[4]{\mbox{The Hong Kong University of Science and Technology}}
\affiliation[5]{\mbox{The Chinese University of Hong Kong Shenzhen}}
\affiliation[6]{\mbox{Tianjin University}}
\contribution[\diamondsuit]{Equal contribution}
\contribution[\text{\Letter}]{Corresponding authors}
\abstract{Self-evolution for robot manipulation policies requires a robot to determine both what to practice and how to evaluate its attempts. Existing policy self-evolution methods typically learn from interactions constrained by predefined tasks and scene-dependent supervision, limiting their applicability to unfamiliar environments. In this paper, we present \textbf{\method}, a general paradigm that couples task self-discovery, execution, self-verification, and policy optimization in a propose–act–verify–improve cognitive loop. A shared vision–language model serves two complementary roles: a task proposer and an execution verifier. The proposer produces executable tasks from scene observations and a vague goal, while the verifier assesses task completion from visual manipulation trajectories. These verified trajectories provide learning signals to drive policy updates, allowing the robot to internalize its interaction experience and automate self-improvement without human assistance. \method accommodates diverse environments and policy architectures. Experiments on ManiSkill and RoboTwin simulations with OpenVLA, OpenVLA-OFT, and $\pi_0$ policies show average success-rate gains of 7.90--12.35\% and 5.76--13.70\% under standard and open-ended instructions, respectively. On a real robot, \method 
achieves a 34.5\% relative improvement in $\pi_{0.5}$'s average success rate across eight tasks, with gains extending to out-of-distribution scenes.
}
\date{\today}
\correspondence{Junliang~Chen@\email{jun-liang.chen@connect.polyu.hk}, Lap-Pui~Chau@\email{lap-pui.chau@polyu.edu.hk}}
\metadata[Project Page]{\url{https://metarobo.github.io/NeuRobot/}}

\begin{document}
\maketitle

\begin{figure}[!htb]
  \centering
  \includegraphics[width=\linewidth]{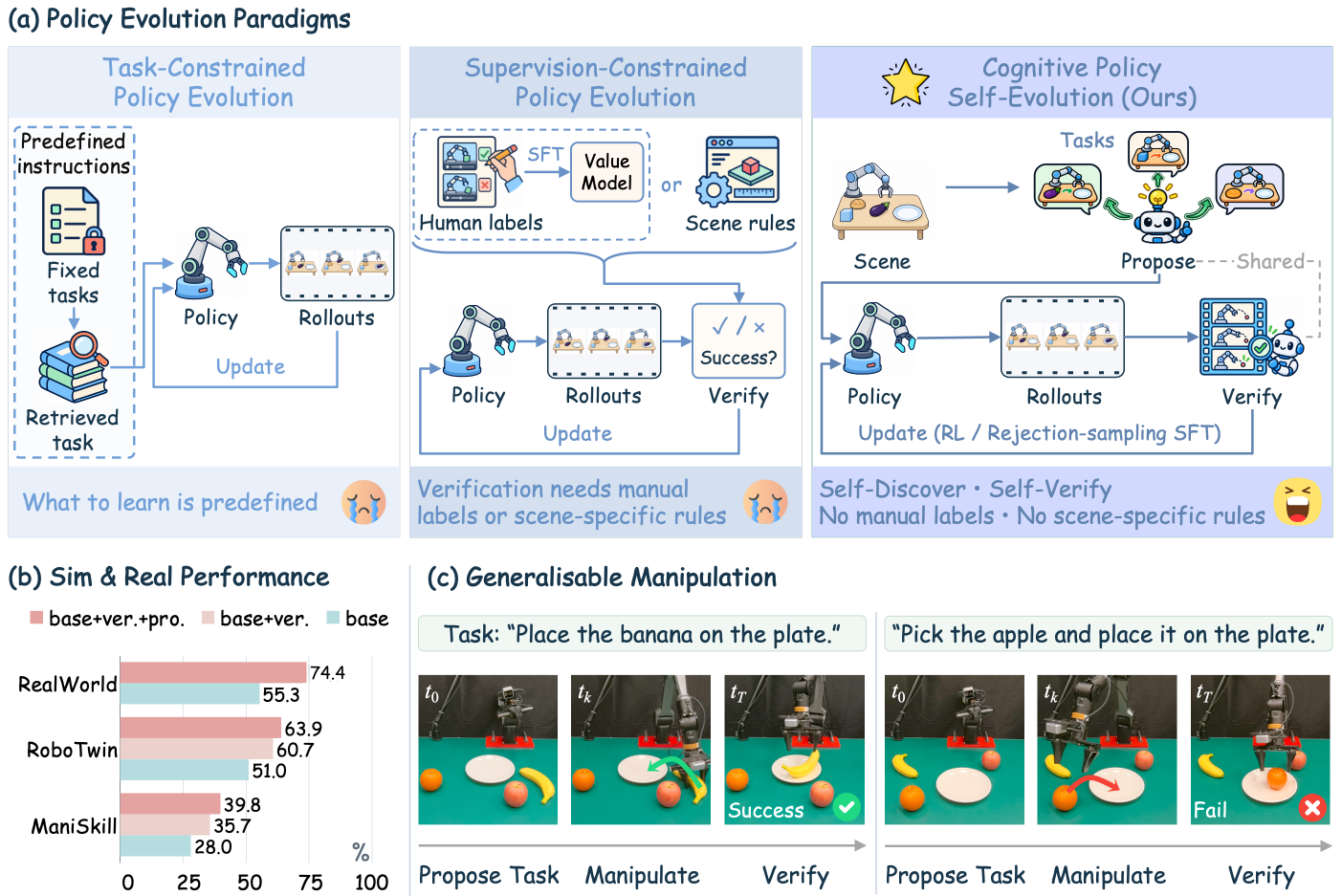}
  \caption{\bffont{\method: manipulation policy self-evolution.} \textbf{(A)} In contrast to task-constrained practice and verification based on human labels or scene-specific rules, \method can propose scene-grounded tasks and verify policy rollouts. Verified experience updates the robot policy through RL or rejection-sampling SFT, without additional human demonstrations. \textbf{(B)} Simulation and real-robot performance comparison of the base policy (Base), verifier-only variant (Base + Ver.), and full proposer--verifier loop (Base + Ver. + Pro.) on ManiSkill, RoboTwin, and real-world scenes. \textbf{(C)} Real-world examples with completion-aware verification: placing the banana on the plate succeeds, whereas placing the wrong object fails the instruction to place the apple.}
  \label{fig:overview}
\end{figure}

\section{Introduction}

Generalist robot policies acquire foundational manipulation capabilities through pretraining on large-scale human demonstration datasets~\citep{openx2023,openvla2024,pi0_2024,pi05_2025}.
Nevertheless, reliable manipulation in target environments still requires further post-training~\citep{openvlaoft2025,pld2025}.
This data-driven adaptation is typically supervised by predefined criteria in simulation~\citep{vlarl2025} or by additional human demonstrations in the real world~\citep{openvlaoft2025}.
However, such supervisions are costly to obtain for complex manipulations, such as long-horizon tasks~\citep{selfimprovingefm2025}, dexterous operations~\citep{dexmulti2026}, and fluid handling~\citep{pebble2021}. Besides, dependence on human participation constrains extension to new scenes~\citep{pld2025}, where the robot is incapable of discovering what to practice, and human-defined criteria feedback is also unavailable.

\begin{figure*}[t]
  \centering
  \includegraphics[width=\linewidth]{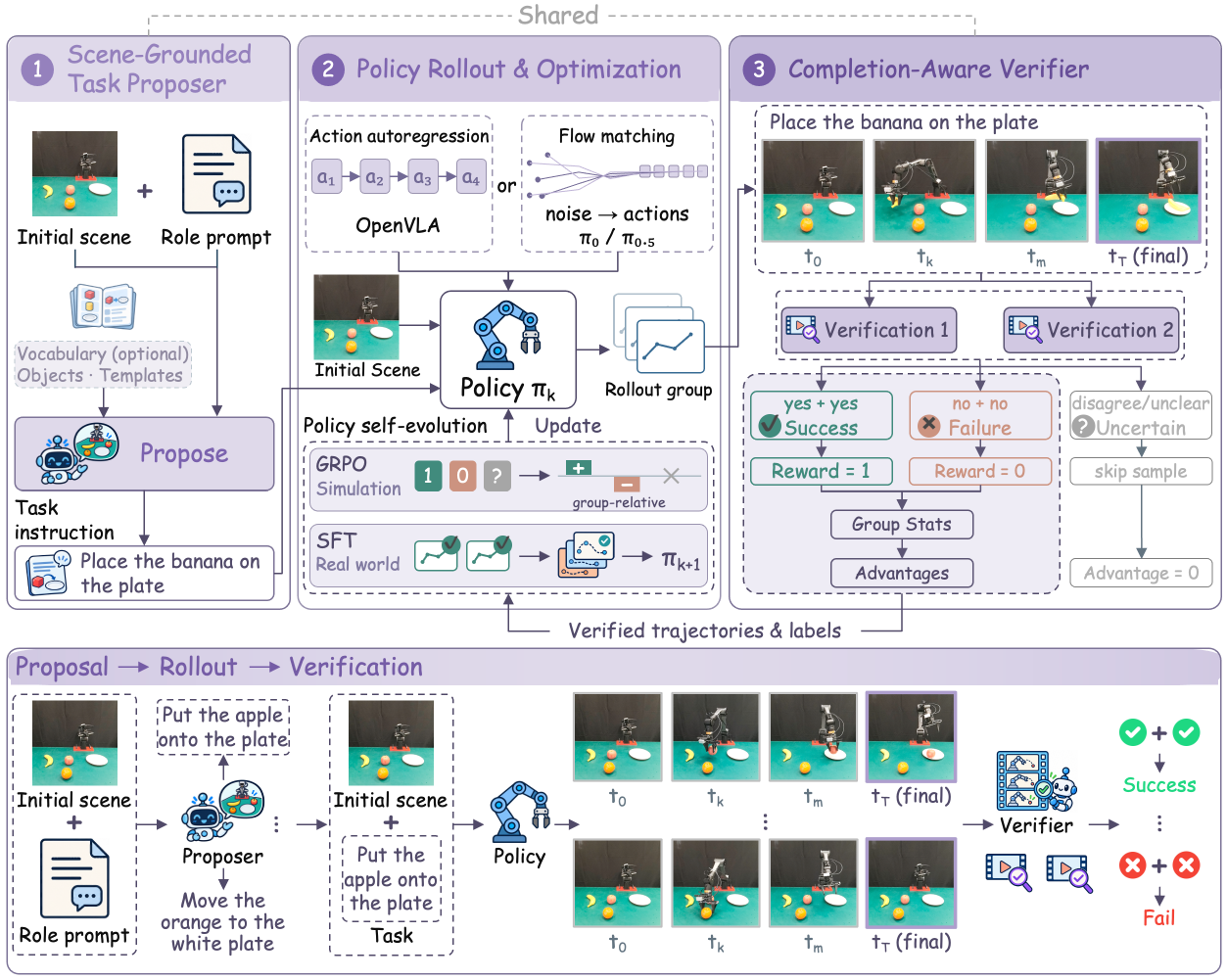}
  \caption{\bffont{Architecture of \method.} \textbf{Top:} A shared frozen VLM proposes scene-grounded tasks and verifies policy rollouts through two-query consensus. Verified outcomes drive policy evolution via GRPO in simulation and SFT in the real world, with uncertain rollouts excluded. \textbf{Bottom:} An example illustrates task proposal, policy rollouts, and verification of successful and failed attempts. }
  \label{fig:architecture}
\end{figure*}

To reduce this reliance on human supervision, recent embodied research has turned to robot self-evolution~\citep{zhou2024autonomousimprovementinstructionfollowing,selfimprovingefm2025,fang2026cantdoagenticrealworld}, inspired by self-improvement in large language models~\citep{absolutezero2025,rzero2025,drzero2026}. The goal is to promote robots' manipulation abilities through learning from autonomous interaction with environments.
Existing approaches broadly fall into two categories: \emph{harness evolution} and \emph{policy evolution}.
Harness evolution freezes a pretrained policy and instead optimizes the external execution strategy, such as task decomposition and skill invocation, to better exploit the existing capabilities of the policy~\citep{harnessvla2026,zhang2026playfulagenticrobotlearning,lu2026aspire}.
By contrast, policy evolution uses reinforcement or supervised learning to internalize interaction experiences in policy parameters, directly improving the policy's manipulation capabilities~\citep{zhou2024autonomousimprovementinstructionfollowing,selfimprovingefm2025,pld2025}.

Nevertheless, existing policy evolution methods remain short of full autonomy~\citep{xiao2026enpireagenticrobotpolicy}. Predominant policy-based methods follow an \emph{interact--evaluate--train} pipeline: the policy rolls out trajectories, each outcome receives a supervisory signal, and labeled data is used to update the policy~\citep{zhou2024autonomousimprovementinstructionfollowing,pld2025}. As illustrated in the first two columns of Fig.~\ref{fig:overview}a, human participation constrains this pipeline at two stages: \emph{(i) Task constraint.} Practice instructions are specified in advance or retrieved from a fixed task library, so what the robot learns is determined before training begins~\citep{zhou2024autonomousimprovementinstructionfollowing,fang2026cantdoagenticrealworld}.
\emph{(ii) Supervision constraint.} To avoid annotation of individual rollouts, some methods train value models to assess them~\citep{selfimprovingefm2025} or use simulator checks to determine success~\citep{pld2025,maniskill3_2024}.
However, the training of value models requires human-labeled data, and the simulator checks rely on manually designed, scene-specific rules~\citep{robotwin2025,maniskill3_2024}.

To automate both task discovery and interaction verification, we introduce \method, a general self-evolution framework for robot manipulation policies. \method enables a robot to self-discover feasible tasks in its environment, practice them, self-verify its own outcomes, and learn from the verified experience, without additional human labeling or demonstrations. Specifically, a shared vision--language model (VLM) serves two complementary roles: a \emph{task proposer} grounds executable tasks in the current scene, while a \emph{trajectory verifier} assesses task completion from the instruction and execution trajectory.
Together with the robot policy, these roles form a cognitive \emph{propose--act--verify--improve} loop, serving as an autonomous engine for manipulation policy evolution (Fig.~\ref{fig:overview}a, right).
Extensive experiments demonstrate that \method is compatible with diverse environments and policy architectures, and that its manipulation improvement can generalize to out-of-distribution (OOD) scenes and open-ended task instructions.
In ManiSkill~\citep{maniskill3_2024} and RoboTwin~\citep{robotwin2025} simulations, \method improves the average success of OpenVLA~\citep{openvla2024}, OpenVLA-OFT~\citep{openvlaoft2025}, and $\pi_0$~\citep{pi0_2024} by 7.90--12.35\% over their base policies, and by 5.76--13.70\% under the open-ended setting. On a real robot, \method improves manipulation performance of the base $\pi_{0.5}$ policy~\citep{pi05_2025} by 7.69--33.33\% across 8 tasks and by 10\% in the average success rate in OOD scenes.

Our contributions are fourfold:
\begin{itemize}[leftmargin=1.25em,itemsep=1pt,topsep=3pt]
  \item We introduce \method, a general paradigm for self-discovery-driven policy evolution for robot manipulation. It enables robots to learn from self-discovered tasks and internalize interaction experiences into policy parameters. The paradigm accommodates diverse environments and policy architectures, and supports both reinforcement and supervised learning modes.
  \item We establish fully autonomous practice through a propose–act–verify–improve cognitive loop. Robots self-propose and execute tasks, self-verify outcomes, and update their policies without additional human assistance during self-evolution.
  \item We develop a scene-grounded task proposer and a completion-aware verifier using a single VLM. The proposer converts vague goals into executable tasks grounded in the observed scene. The verifier assesses task completion from the execution trajectory,  providing signals for policy learning.
  % \item Extensive simulation experiments on ManiSkill and RoboTwin show consistent success-rate gains over OpenVLA, OpenVLA-OFT, and $\pi_0$ baselines under standard and open-ended instructions. Real-robot experiments show relatively improved success rates of 34.5\% across eight manipulation tasks, and this gain can generalize to out-of-distribution scenes.
  \item Extensive simulation experiments on ManiSkill and RoboTwin show consistent success-rate gains over OpenVLA, OpenVLA-OFT, and $\pi_0$ baselines under standard and open-ended instructions. Real-robot experiments demonstrate a 34.5\% relative improvement in average success across eight manipulation tasks, and this gain can generalize to out-of-distribution scenes.
\end{itemize}

\section{Related Work}

\subsection{Generalist Policy Pre- and Post-Training}

Robot foundation models learn transferable policy priors from diverse human demonstrations of manipulation.
RT-X scales policy learning across robot embodiments~\citep{openx2023}, while RT-2~\citep{rt2_2023} and OpenVLA~\citep{openvla2024} transfer vision-language pretraining to robotic control through action-token prediction.
$\pi_0$~\citep{pi0_2024} integrates flow-based control into a pretrained VLM.
Building on $\pi_0$, $\pi_{0.5}$~\citep{pi05_2025} broadens generalization through co-training on heterogeneous robotic and semantic tasks.
These pretrained capabilities of robot foundation models can be strengthened and adapted to target environments through supervised fine-tuning (SFT) or reinforcement learning (RL).

SFT adapts manipulation policies by imitating target-domain demonstrations, using action-token prediction~\citep{openvla2024}, continuous-action regression~\citep{openvlaoft2025}, or diffusion objectives~\citep{octo2024}.
These adaptation pipelines typically depend on additional human demonstrations.
RL offers an alternative when demonstrations are expensive, either directly optimizing pretrained policies through interaction~\citep{selfimprovingefm2025,vlarl2025} or collecting improved trajectories for subsequent SFT~\citep{pld2025}.
Supporting both SFT and RL, \method investigates whether robots can autonomously propose practice tasks, collect interaction experience, and generate learning feedback to post-train their policies without additional human assistance.

\subsection{Self-Evolving Robot Manipulation}

Robotic manipulation self-evolution broadly follows two routes: harness evolution and policy evolution.
Harness evolution keeps the base model weights fixed while improving the runtime scaffold through memory abstraction~\cite{li2026physmemscalingtesttimephysical}, reusable skill acquisition~\cite{zhang2026playfulagenticrobotlearning,lu2026aspire}, and failure-driven skill repair~\cite{yu2026retracecrossstagefailureattribution}.
Policy evolution updates policy parameters from self-generated experience, spanning success-filtered self-training~\cite{zhou2024autonomousimprovementinstructionfollowing}, residual-policy distillation~\cite{pld2025}, RL with learned rewards~\cite{selfimprovingefm2025}, and model-based refinement~\cite{chen2026robotselfimprovementhumanvideodynamics,yang2026riseselfimprovingrobotpolicy}.
Agentic frameworks further automate task selection for residual RL~\cite{fang2026cantdoagenticrealworld} and policy optimization~\cite{xiao2026enpireagenticrobotpolicy}.
Nevertheless, policy improvement is commonly organized around given downstream tasks: SOAR and FIND select from predefined task sets~\cite{zhou2024autonomousimprovementinstructionfollowing,fang2026cantdoagenticrealworld}, while ENPIRE constructs task-specific verifiers with human input~\cite{xiao2026enpireagenticrobotpolicy}.
These dependencies leave practice objectives or feedback construction partly specified by humans. In contrast,
our NeuRobot presents a fully autonomous paradigm for policy evolution in which a scene-grounded proposer and a trajectory verifier serve as evolution infrastructure for autonomous task and feedback generation.
Verified interaction experience is then internalized in the same generalist robot policy to improve its manipulation capabilities, while the framework accommodates different policy architectures.

% Merged into the Overview subsection in sec/4_method.tex.

\section{Methodology}

% % \begin{comment}

\subsection{Overview}

\bffont{Problem setup.} Given an instruction-conditioned robot policy \(\pi_{\theta_0}\) and a resettable environment \(\mathcal E\), we seek an improved policy \(\pi_{\theta_K}\) after \(K\) rounds of autonomous practice. The robot should discover practice tasks and evaluate its attempts without additional human demonstrations, human-provided labels, or externally supplied scene-specific rewards.

\noindent\bffont{Autonomous practice loop.} NeuRobot realizes this improvement through a propose–\allowbreak{}act–\allowbreak{}verify–\allowbreak{}improve loop (Fig.~\ref{fig:architecture}). A shared VLM serves as a scene-grounded task proposer \(P_\phi\) and a completion-aware trajectory verifier \(V_\phi\) through distinct role prompts. At round \(k\), the proposer generates task candidates $g_i$ from the initial visual observation \(o_i^0\) of scene state \(e_i\). After validity filtering, the current policy \(\pi_{\theta_k}\) executes accepted tasks, collecting trajectories
$\tau_{ij}$, where $j$ indexes execution attempts. The verifier assesses task completion using $g_i$ and visual evidence spanning $\tau_{ij}$. It evaluates task completion twice and assigns a label $\hat y_{ij}$:
success, failure, or uncertain. Tasks, trajectories, and labels form the verifiable interaction experience \(\mathcal D_k=(g_i,\tau_{ij},\hat y_{ij})\), which supports policy updates through reinforcement learning in simulation or success-filtered supervised fine-tuning in the real world. Starting from \(\theta_0\), we repeat the following loop for \(k=0,\ldots,K-1\) to obtain a self-improved \(\theta_K\):
\begin{equation}
\label{eq:practice_loop}
\begin{aligned}
g_i
&\sim P_\phi(\cdot \mid o_i^0),\\
\tau_{ij}
&\sim p_{\theta_k}^{\mathcal E}(\cdot \mid e_i,g_i),\\
\hat y_{ij}
&= V_\phi(g_i,\tau_{ij}),\\
\theta_{k+1}
&= \operatorname{Update}(\theta_k,\mathcal D_k).
\end{aligned}
\end{equation}
Here, $p_{\theta_k}^{\mathcal E}$ denotes the distribution of
trajectories generated by executing $\pi_{\theta_k}$ in $\mathcal E$.

\subsection{Scene-Grounded Task Proposal}

Autonomous practice requires turning a vague goal into a concrete manipulation task grounded in the current scene.
For example, a vague goal such as sorting leaves the participating objects, destinations, and action order unspecified.
We therefore give the proposer a cognitive role: It resolves these choices through visual reasoning, turning the goal into explicit manipulation instructions.
% In sorting, it assigns identified objects to specified categories, maps the categories to visible containers, and orders the resulting moves.

As illustrated in Fig.~\ref{fig:architecture}, the frozen proposer $P_\phi$ receives the initial observation $o_i^0$ and a role prompt specifying the goal and manipulation context.
Its structured outputs are parsed and checked for format consistency to obtain candidate natural-language instructions.
The selected $g_i$ conditions policy execution and provides the task reference for trajectory verification.
This language interface supports both locally deployed VLMs and agentic backends without tying task proposal to a particular backend implementation.

In simulation, an optional dictionary standardizes object names and manipulation templates for quantitative comparison with native benchmark tasks, while the proposer grounds template slots in the observed scene.
Without a dictionary, object names and task wording are generated from the observation and goal (details are in Appendix~\ref{app:proposer_verifier}).

\subsection{Completion-Aware Trajectory Verification}
Autonomous practice requires determining whether the proposed task
was completed. However, a locally plausible action does not establish task completion: grasping an object may not lead to the requested placement,
and moving the wrong object fails the instruction (Fig.~\ref{fig:overview}c).
We therefore assess each complete attempt against $g_i$, using
trajectory-level evidence to distinguish partial progress from
task fulfillment.

Specifically, the verifier
$V_\phi$ receives $g_i$ and visual observations sampled across
$\tau_{ij}$, covering the initial scene, intermediate execution,
and final state (Fig.~\ref{fig:architecture}).
This temporal context helps resolve object identity and reveal
task-relevant state changes, allowing the verifier to assess
whether the instructed manipulation was completed during
the rollout.

Moreover, false success verification would reinforce failed behavior through
rewards or imitation.
To this end, we apply a double-verification strategy, in which we query the same verifier
twice with the same prompt and visual evidence, without
supplying the first response to the second query.
Let $v_{ij}^{(r)} \in \{\text{yes},\text{no},\text{unknown}\}$
denote the parsed completion decision from query
$r \in \{1,2\}$.
We assign the trajectory label by consensus:
\begin{equation}
\hat y_{ij} =
\begin{cases}
\text{SUCCESS},
& v_{ij}^{(1)} = v_{ij}^{(2)} = \text{yes},\\
\text{FAILURE},
& v_{ij}^{(1)} = v_{ij}^{(2)} = \text{no},\\
\text{UNCERTAIN},
& \text{otherwise}.
\end{cases}
\end{equation}

\subsection{Policy Evolution from Verifiable Interaction}

Learning from autonomous practice requires converting task-level judgments into policy updates while accounting for uncertainty and interaction cost. 
We therefore use agreed verification outcomes as rewards in simulation and success-filtered trajectories as supervision in the real world (Fig.~\ref{fig:architecture}).
The proposer and verifier remain frozen throughout.

\noindent\bffont{Simulation: online evolution with masked GRPO.}
In simulation, the current policy collects a group of rollouts for each proposed task from the same initial scene, allowing outcomes to be compared under identical conditions.
The trajectory verification $\hat y_{ij}$ defines a binary completion reward $R_{ij}$ and a validity mask $m_{ij}$:
% Simulation permits repeated attempts under the same task and scene conditions, enabling relative comparisons of their outcomes.
% For each proposed task, we sample a group of rollouts; the trajectory verification $\hat y_{ij}$ defines a binary completion reward $R_{ij}$ and a validity mask $m_{ij}$:
% At round $k$, we collect $G$ rollouts $\{\tau_{ij}\}_{j=1}^{G}$ for each proposed task $g_i$ and initial scene $e_i$ using $\pi_{\theta_k}$.
% The verifier labels define a binary completion reward and a validity mask:
\begin{equation}
\begin{aligned}
R_{ij}
&= \mathbf{1}[\hat y_{ij}=\mathrm{SUCCESS}],\\
m_{ij}
&= \mathbf{1}[\hat y_{ij}\neq\mathrm{UNCERTAIN}].
\end{aligned}
\end{equation}
Only rewards with $m_{ij}=1$ contribute to the group mean $\mu_i$ and standard deviation $\sigma_i$, yielding the trajectory advantage
\begin{equation}
A_{ij}
=
m_{ij}\frac{R_{ij}-\mu_i}{\sigma_i+\epsilon},
\end{equation}
where $\epsilon>0$ stabilizes normalization.
Uncertain rollouts receive zero advantage; groups with no agreed outcomes or no reward variation are likewise assigned zero advantage.
These advantages are shared across valid rollout steps in a clipped GRPO update~\citep{deepseekmath2024}.
% Simulator success signals serve evaluation and diagnostics; NeuRobot's training rewards come from the verifier.

\noindent\bffont{Real world: offline evolution with selected trajectories.}
Physical interaction is costly, motivating an offline update that reuses collected experience. We retain the proposal-execution-verification interface and use the verifier's decisions to select training trajectories $\mathcal D_k^{+}$:
% Among valid executions in $\mathcal D_k$, we retain those labeled successful:
\begin{equation}
\mathcal D_k^{+}
=
\left\{
(g_i,\tau_{ij})
\,\middle|\,
\hat y_{ij}=\mathrm{SUCCESS}
\right\}.
\end{equation}
From these trajectories, we extract training windows $\mathcal W(\mathcal D_k^+)$, each pairing the observation context $h$, original instruction $g$, and executed action chunk $\mathbf a$. 
We fine-tune the policy $\theta$ by minimizing
% We minimize the native supervised loss $\mathcal L_{\mathrm{real}}$ of the policy $\theta$,
\begin{equation}
  \mathcal L_{\mathrm{real}}(\theta)=
  \mathbb E_{(h,g,\mathbf a)\sim\mathcal W(\mathcal D_k^+)}
  \big[\ell_{\mathrm{sup}}(\theta;h,g,\mathbf a)\big],
\end{equation}
where $\ell_{\mathrm{sup}}$ is the policy's native supervised loss. As a result, the collected experience will be internalized in the policy to achieve manipulation evolution.

% The selected trajectories remain pseudo-labeled: false-positive verification can still admit failed behavior into training.

% We extract training examples that pair policy observations and task instructions with recorded action chunks.
% The policy is fine-tuned with its native supervised objective; our real-world $\pi_{0.5}$ implementation uses flow matching.
% Outcome-based selection changes the empirical behavior distribution used for supervision, concentrating updates on verifier-accepted attempts.
% False-positive judgments can nevertheless admit unsuccessful trajectories into the training set.
% The resulting policy can be redeployed for further practice.

% \begin{figure}[t]
%   \centering
%   \includegraphics[width=\linewidth]{prism-uploads/figure3_real_world_setup.pdf}
%   \caption{\textbf{Real-world experimental setup.} A Piper arm equipped with a parallel gripper and a RealSense camera operates in a tabletop workspace. The object set includes laboratory vessels, cups, geometric objects, and fruit- and bakery-shaped objects.}
%   \label{fig:real_setup}
% \end{figure}

% \end{comment}

\section{Experiments}
\newcommand{\sr}[2]{#1\ensuremath{\,{\scriptstyle\pm#2}}}

\begin{figure}[t]
  \centering
  \includegraphics[width=.84\linewidth]{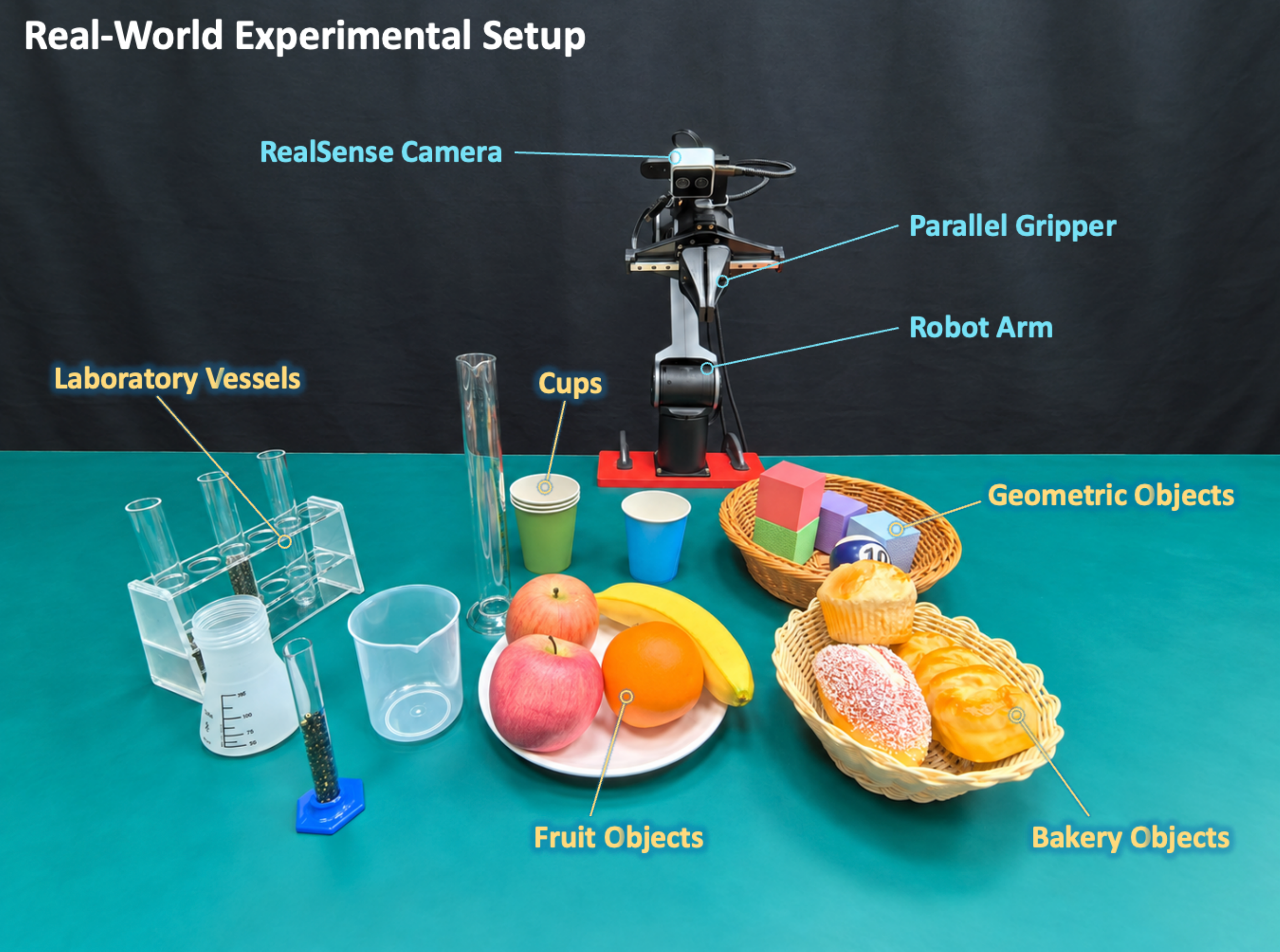}
  \captionsetup{belowskip=\baselineskip}% Preserve the original caption height.
  \caption{\bffont{Real-world experimental platform.} A Piper arm has a parallel gripper and a wrist-mounted camera. It supports tabletop pick-and-place, object sorting, and laboratory manipulation.}
  \label{fig:real_setup}
  % \vspace{-16pt}
\end{figure}

% Our experiments are organized around four questions:
% \textbf{Q1} Does autonomous practice improve held-out task success?
% \textbf{Q2} Does improvement transfer beyond the proposal distribution?
% \textbf{Q3} Is the loop compatible with distinct policy architectures and embodiments?
% \textbf{Q4} Which proposal, verification, and update choices are necessary?

\begin{table*}[t]
\captionsetup{skip=3pt}
\caption{\bffont{Success rates (\%, \(\uparrow\)) in ManiSkill  under language and scene shifts.} Std. and OE denote standard and open-ended instructions. Each condition reports mean \(\pm\) standard deviation over three seeds. Avg. is the unweighted mean across in-domain and out-of-distribution scenes. \verifieronly uses verification only; \method adds autonomous task proposal. \bffont{Bold} marks the best performance.}
\label{tab:maniskill}
\centering
\begingroup
\small
\setlength{\tabcolsep}{3pt}
\renewcommand{\arraystretch}{1.25}

% Source: uploaded ManiSkill results, 2026-10-28;
% fractional rates converted to percentages.
% Avg. is computed from the four original condition means
% before rounding; aggregate SDs require per-seed results.

\begin{tabularx}{\linewidth}{@{}llc*{4}{>{\centering\arraybackslash}X}c@{}}
\toprule
\multirow{2}{*}{Backbone} &
\multirow{2}{*}{Method} &
\multirow{2}{*}{Instr.} &
\multirow{2}{*}{In-domain} &
\multicolumn{3}{c}{Out-of-distribution} &
\multirow{2}{*}{Avg.}\\
\cmidrule(lr){5-7}
& & & & Vision & Semantics & Execution & \\
\midrule

% ==================== OpenVLA ====================

% Base
 & \multirow{2}{*}{Base} & Std. &
\sr{54.86}{6.87} & \sr{39.86}{2.21} &
\sr{32.92}{2.57} & \sr{39.35}{4.40} & 41.75\\

 & & OE &
\sr{32.78}{2.83} & \sr{32.17}{2.18} &
\sr{26.52}{1.78} & \sr{30.42}{0.52} & 30.47\\

% Verifier Only
% Use negative multirow to avoid rowcolor covering the text.
\rowcolor[HTML]{dfd9ea}
\cellcolor{white} & & Std. &
\sr{62.50}{7.80} & \sr{42.08}{2.36} &
\sr{37.08}{3.35} & \sr{44.21}{1.64} & 46.47\\

\rowcolor[HTML]{dfd9ea}
\cellcolor{white} & \multirow{-2}{*}{\verifieronly} & OE &
\sr{38.19}{4.06} & \sr{35.89}{1.82} &
\sr{30.14}{1.27} & \sr{34.72}{1.18} & 34.74\\

% NeuRobot (ours)
\rowcolor[HTML]{d4cbe3}
\cellcolor{white} & & Std. &
\sr{\bffont{68.75}}{4.50} &
\sr{\bffont{45.42}}{0.90} &
\sr{\bffont{39.44}}{2.05} &
\sr{\bffont{47.69}}{1.43} &
\bffont{50.32}\\

\rowcolor[HTML]{d4cbe3}
\cellcolor{white}\multirow{-6}{*}{OpenVLA} &
\multirow{-2}{*}{\bffont{\method (ours)}} & OE &
\sr{\bffont{46.67}}{3.02} &
\sr{\bffont{42.56}}{0.98} &
\sr{\bffont{34.47}}{1.37} &
\sr{\bffont{42.96}}{2.81} &
\bffont{41.66}\\

\midrule

% ==================== pi_0 ====================

% Base
 & \multirow{2}{*}{Base} & Std. &
\sr{42.71}{6.83} & \sr{35.56}{3.44} &
\sr{25.28}{1.19} & \sr{14.81}{1.18} & 29.59\\

 & & OE &
\sr{34.44}{3.16} & \sr{33.03}{1.38} &
\sr{24.28}{1.24} & \sr{14.21}{0.46} & 26.49\\

% Verifier Only
% Use negative multirow to avoid rowcolor covering the text.
\rowcolor[HTML]{dfd9ea}
\cellcolor{white} & & Std. &
\sr{52.08}{1.70} & \sr{48.75}{2.38} &
\sr{31.67}{0.59} & \sr{18.06}{1.13} & 37.64\\

\rowcolor[HTML]{dfd9ea}
\cellcolor{white} & \multirow{-2}{*}{\verifieronly} & OE &
\sr{44.72}{2.89} & \sr{43.42}{1.41} &
\sr{30.36}{1.43} & \sr{16.30}{1.16} & 33.70\\

% NeuRobot (ours)
\rowcolor[HTML]{d4cbe3}
\cellcolor{white} & & Std. &
\sr{\bffont{61.81}}{1.96} &
\sr{\bffont{51.39}}{2.55} &
\sr{\bffont{35.83}}{1.77} &
\sr{\bffont{18.75}}{2.04} &
\bffont{41.94}\\

\rowcolor[HTML]{d4cbe3}
\cellcolor{white}\multirow{-6}{*}{\(\pi_0\)} &
\multirow{-2}{*}{\bffont{\method (ours)}} & OE &
\sr{\bffont{51.81}}{2.64} &
\sr{\bffont{48.33}}{3.40} &
\sr{\bffont{32.92}}{0.68} &
\sr{\bffont{17.22}}{0.45} &
\bffont{37.57}\\

\bottomrule
\end{tabularx}
\endgroup
\end{table*}

\begin{table*}[t]
\captionsetup{skip=3pt}
\caption{\bffont{Success rates (\%, $\uparrow$) in RoboTwin on three manipulation tasks.} Each task is evaluated with standard (Std.) and open-ended (OE) instructions. Values are mean $\pm$ standard deviation over three seeds. \bffont{Bold} marks the best performance.}
\label{tab:robotwin}
\centering
\begingroup
\small
\setlength{\tabcolsep}{3pt}
\renewcommand{\arraystretch}{1.25}

% Source: updated RoboTwin results uploaded 2026-11-02;
% fractions converted to percentages.
% pi_0 Base Avg. recomputed from the six updated conditions,
% as confirmed by the author.

\begin{tabularx}{\linewidth}{@{}ll*{6}{>{\centering\arraybackslash}X}c@{}}
\toprule
\multirow{2}{*}{Backbone} &
\multirow{2}{*}{Method} &
\multicolumn{2}{c}{Beat block with hammer} &
\multicolumn{2}{c}{Place container on plate} &
\multicolumn{2}{c}{Place empty cup} &
\multirow{2}{*}{Avg.}\\
\cmidrule(lr){3-4}
\cmidrule(lr){5-6}
\cmidrule(lr){7-8}
& & Std. & OE & Std. & OE & Std. & OE & \\
\midrule

% ==================== OpenVLA-OFT ====================

% Base
\cellcolor{white} & Base &
\sr{21.88}{1.10} & \sr{17.62}{0.14} &
\sr{62.76}{6.03} & \sr{61.92}{2.08} &
\sr{73.18}{3.51} & \sr{68.69}{3.30} & 51.01\\

% Verifier Only
\rowcolor[HTML]{dfd9ea}
\cellcolor{white} & \verifieronly &
\sr{26.56}{1.91} & \sr{20.80}{1.95} &
\sr{81.25}{2.30} & \sr{78.41}{1.34} &
\sr{79.17}{1.47} & \sr{78.01}{2.01} & 60.70\\

% NeuRobot (ours)
\rowcolor[HTML]{d4cbe3}
\cellcolor{white}\multirow{-3}{*}{\shortstack[l]{OpenVLA-\\OFT}} &
\bffont{\method (ours)} &
\sr{\bffont{26.82}}{0.74} &
\sr{\bffont{26.59}}{0.71} &
\sr{\bffont{88.02}}{2.58} &
\sr{\bffont{84.38}}{0.61} &
\sr{\bffont{79.43}}{2.42} &
\sr{\bffont{78.36}}{0.66} &
\bffont{63.93}\\

\midrule

% ==================== pi_0 ====================

% Base
\cellcolor{white} & Base &
\sr{37.76}{1.97} & \sr{35.97}{1.54} &
\sr{72.66}{2.71} & \sr{74.97}{1.92} &
\sr{74.22}{1.69} & \sr{75.29}{2.43} & 61.81\\

% Verifier Only
\rowcolor[HTML]{dfd9ea}
\cellcolor{white} & \verifieronly &
\sr{41.15}{2.51} & \sr{40.12}{3.21} &
\sr{73.70}{3.52} & \sr{77.92}{2.22} &
\sr{77.60}{1.61} & \sr{80.34}{1.59} & 65.14\\

% NeuRobot (ours)
\rowcolor[HTML]{d4cbe3}
\cellcolor{white}\multirow{-3}{*}{$\pi_0$} &
\bffont{\method (ours)} &
\sr{\bffont{50.52}}{3.16} &
\sr{\bffont{40.68}}{1.81} &
\sr{\bffont{75.00}}{3.41} &
\sr{\bffont{78.27}}{3.53} &
\sr{\bffont{82.81}}{1.10} &
\sr{\bffont{84.55}}{1.41} &
\bffont{68.64}\\

\bottomrule
\end{tabularx}
\endgroup
\end{table*}

\subsection{Experimental Setup}

\bffont{Platforms and baselines.}
We evaluate in the ManiSkill simulation~\citep{maniskill3_2024} with OpenVLA~\citep{openvla2024} and $\pi_0$~\citep{pi0_2024}, and in the RoboTwin simulation~\citep{robotwin2025} with OpenVLA-OFT~\citep{openvlaoft2025} and $\pi_0$.
For each policy backbone, we compare \bffont{Base}, the initialized policy before autonomous practice; \bffont{\verifieronly}, which practices benchmark-supplied tasks using the same verification and policy-update procedure; and \bffont{\method}, which additionally proposes scene-grounded tasks.
Real-world experiments use a Piper arm with a parallel gripper and RealSense cameras in a tabletop workspace and on the robot wrist (Fig.~\ref{fig:real_setup}).
We compare an SFT-initialized $\pi_{0.5}$~\citep{pi05_2025} policy with its evolved counterpart on single-step, sorting, and chemistry tasks.

\begin{figure*}[t]
  \centering
  \includegraphics[width=\linewidth]{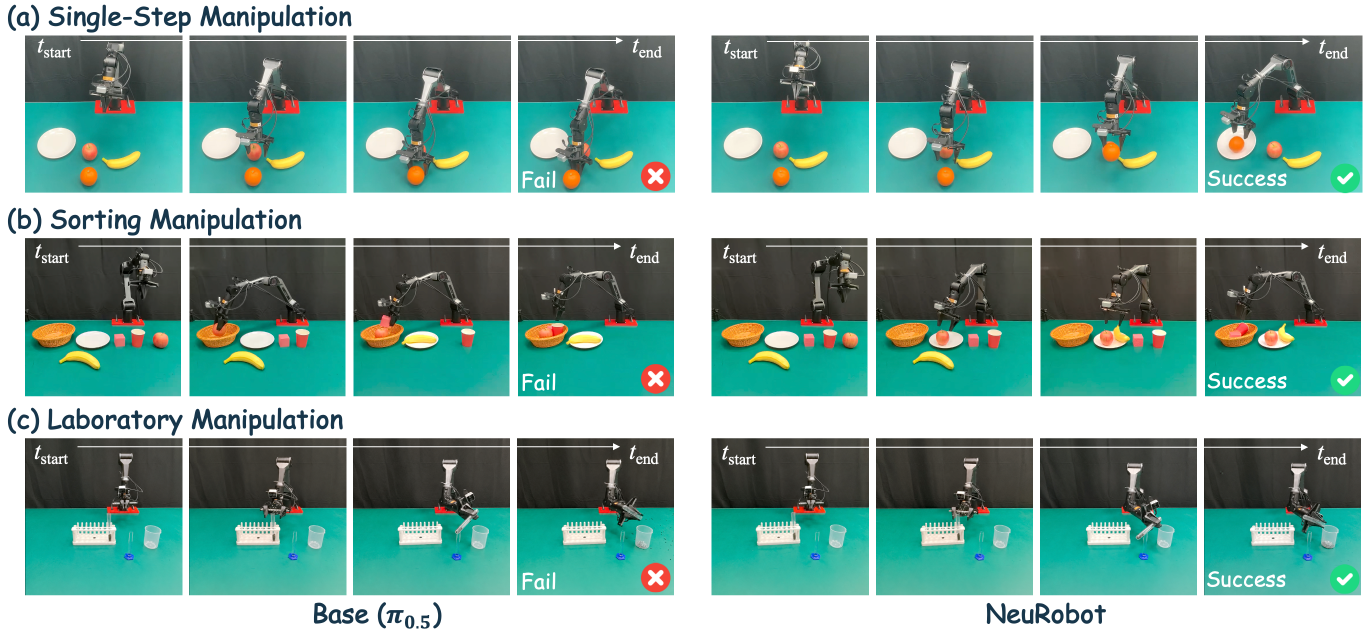}
  \caption{\bffont{Qualitative performance of real-robot policy evolution.} Frame sequences compare $\pi_{0.5}$ before (left) and after (right) autonomous practice with \method\ on (a) single-step manipulation, (b) object sorting, and (c) laboratory manipulation. Final frames show task outcomes.}
  \label{fig:real_rollouts}
\end{figure*}

\noindent\bffont{Implementation and evaluation.}
The default simulation implementation uses a shared frozen Qwen3.5-4B for task proposal and verification, with distinct role prompts and two-query consensus. Policies are updated with masked GRPO using groups of eight rollouts.
The real-robot deployment uses local or agentic backends to provide task proposals and verification. The verifier-selected trajectories provide supervision for $\pi_{0.5}$'s native flow-matching SFT.
Both routes keep the proposal and verification models fixed during evolving robot policies.
Simulation evaluation crosses standard and open-ended instructions in in-domain scenes; ManiSkill additionally tests visual, semantic, and execution shifts. Real-robot evaluation covers eight tasks and four out-of-distribution conditions, including changes in objects, containers, both, and object counts.
The primary metric is task success rate (\%): simulator state checks determine simulation outcomes, while humans judge real-robot completion. 
% Besides, we report mean success and standard deviation, predictive values, accuracy, and recall.
% Simulation policy success is reported as mean $\pm$ standard deviation over three seeds.
We further assess verification quality using positive and negative predictive values (PPV and NPV), accuracy, and recall.
Appendix \ref{app:eval} provides more details.

\begin{table}[t]
\caption{
\bffont{Quantitative performance of Real-robot policy evolution.} We evaluate success rates (\%, $\uparrow$) before and after autonomous practice with \method on eight real-world tasks. \bffont{Bold} marks the higher success rate.}
\label{tab:real}
\centering
\begingroup
\small
\setlength{\tabcolsep}{3pt}
\renewcommand{\arraystretch}{1.12}
% Source: uploaded real-world results, 2026-11-02; values are already percentages.
% Gains use the reported values. Trial counts, uncertainty, and evolution rounds were not supplied.
% Pouring, cleaning, and the overall average intentionally remain empty.
\begin{tabular*}{\linewidth}{@{\extracolsep{\fill}}lccc@{}}
\toprule
Task & \makecell{Base policy\\($\pi_{0.5}$)} & \method & \makecell{Gain\\(\%)}\\
\midrule
\multicolumn{4}{@{}l}{\emph{Single-step manipulation}}\\
Apple & 60.00 & \bffont{93.33} & +33.33\\
Orange & 46.67 & \bffont{66.67} & +20.00\\
Banana & 66.67 & \bffont{80.00} & +13.33\\
\midrule
\multicolumn{4}{@{}l}{\emph{Laboratory manipulation}}\\
Test tube & 40.00 & \bffont{68.00} & +28.00 \\
Graduated Cylinder & 60.00 & \bffont{72.00}& +12.00 \\
\midrule
\multicolumn{4}{@{}l}{\emph{Sorting manipulation}}\\
2 objects & 61.54 & \bffont{84.62} & +23.08\\
3 objects & 61.54 & \bffont{69.23} & +7.69\\
4 objects & 46.15 & \bffont{61.54} & +15.39\\
\midrule
\noalign{\begingroup\color[HTML]{d4cbe3}\hrule width\linewidth height0pt depth\dimexpr\ht\csname @arstrutbox\endcsname+\dp\csname @arstrutbox\endcsname\relax\kern-\dimexpr\ht\csname @arstrutbox\endcsname+\dp\csname @arstrutbox\endcsname\relax\endgroup}
Overall average & 55.32 & \bffont{74.42} & +19.10 \\
\bottomrule
\end{tabular*}
\endgroup
% \vspace{-16pt}
\end{table}

\subsection{Simulation Experiments }
We assess NeuRobot's effectiveness and generality by comparing it with base policies and its verifier-only variant on ManiSkill and RoboTwin.

\noindent\bffont{ManiSkill: self-evolution and generalization.}
We first test whether autonomous practice improves different policy architectures and whether these gains extend to language and scene shifts.
Table~\ref{tab:maniskill} compares Base, \verifieronly, and \method with autoregressive OpenVLA and flow-based $\pi_0$, using standard and open-ended instructions in in-domain and out-of-distribution scenes.
Averaged over the four scene regimes, \method improves OpenVLA and $\pi_0$ over Base by 8.57\% and 12.35\% under standard instructions, and by 11.19\% and 11.08\% under open-ended instructions, respectively.
The gains extend to every OOD condition: 5.56--12.54\% for OpenVLA and 3.01--15.83\% for $\pi_0$ across both instruction modes.
\method exceeds \verifieronly by 3.85--6.92\% across the four averages, supporting the contribution of discovering scene-grounded tasks alongside learning from verified outcomes.
These results support self-evolution across policy architectures, with gains extending to open-ended instructions and OOD scenes.

\noindent\bffont{RoboTwin: applicability across simulation platforms.}
We next test whether the same autonomous practice loop remains effective on another simulation platform. We evaluate OpenVLA-OFT and $\pi_0$ on three manipulation tasks under standard and open-ended instructions in RoboTwin (Table~\ref{tab:robotwin}).
Average success across the six task-instruction conditions increases from 51.01\% to 63.93\% for OpenVLA-OFT and from 61.81\% to 68.64\% for $\pi_0$, gains of 12.92\% and 6.83\% over Base and 3.23\% and 3.50\% over \verifieronly.
These results support the applicability of our method across simulation platforms.

\subsection{Real-World Experiments}
\label{subsec: real_world_exp}

We test whether autonomous practice improves physical manipulation and whether the gains extend to OOD scenes.
On the Piper platform, we compare the SFT-initialized $\pi_{0.5}$ policy with its evolved counterpart.

\noindent\bffont{Policy self-evolution in the physical world.}
To test the practice loop beyond simulation, we retain task proposal and trajectory verification, and fine-tune $\pi_{0.5}$ on verifier-accepted executions using its native flow-matching objective.
We evaluate eight real-world tasks spanning single-step, sorting, and laboratory manipulation (Table~\ref{tab:real}).
\method raises average success from 55.32\% to 74.42\%, a gain of 19.10\%, with improvements in all eight tasks.
Improvement ranges are 13.33--33.33\% for single-step manipulation, 7.69--23.08\% for sorting manipulation, and 12.00--28.00\% for laboratory manipulation.
Figure~\ref{fig:real_rollouts} complements these results with examples of failed base-policy attempts and successful completion after evolution across all three manipulation families.
Together with the simulation results, these gains support the applicability of our policy self-evolution pipeline across simulated and physical environments, with reinforcement and supervised policy updates, respectively.

\begin{figure}[t]
  \centering
  \includegraphics[width=.68\linewidth]{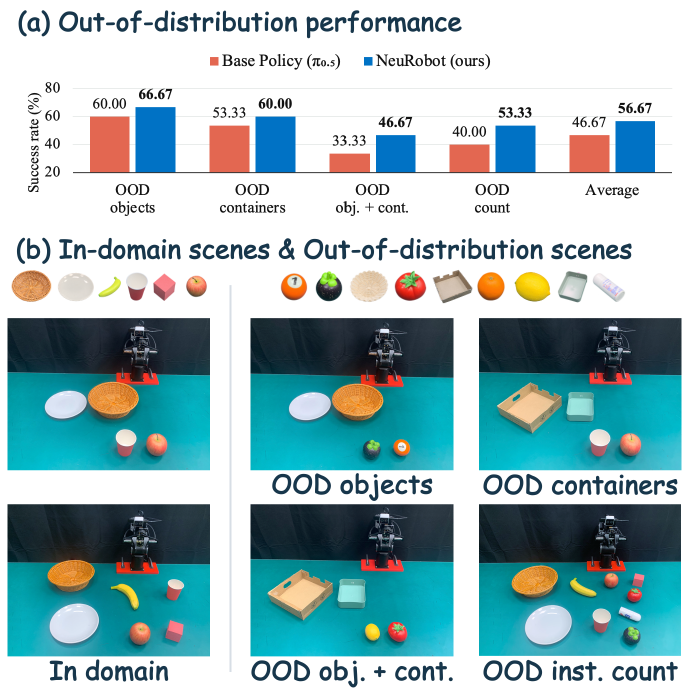}
  \captionsetup{belowskip=\baselineskip}% Preserve the original caption height.
  \caption{\bffont{Real-world OOD performance and evaluation scenes.} (a) Success rates (\%) of the base $\pi_{0.5}$ policy and \method under changes in objects, containers, both, and instance counts. Average denotes the mean over these four conditions. (b) Representative in-domain and OOD scenes.}
  \label{fig:ood_scenes}
  % \vspace{-16pt}
\end{figure}

\noindent\bffont{Generalization to OOD scenes in the physical world.}
To test generalization beyond nominal scenes, we compare the base and evolved policies under changes in scene semantics, including object identities, receiving containers, and both jointly. We also test the change in instance counts. Quantitative results are shown in Figure ~\ref{fig:ood_scenes}.
\method improves success in all four OOD conditions, raising the mean from 46.67\% to 56.67\% (+10.00\%).
Success increases from 33.33\% to 46.67\% under simultaneous object and container changes, and from 40.00\% to 53.33\% under changes in instance counts.
The gains under object and container substitutions and changes in scene composition support generalization of the self-evolved policy beyond nominal configurations. 
Joint object and container changes remain the hardest condition, indicating that generalization to combined shifts is challenging.

\subsection{Ablation Study}
\label{sec:ablations}

We ablate temporal evidence, double verification, verification granularity, and VLM choice using OpenVLA-OFT in RoboTwin.
Tables~\ref{tab:ablation_verifier} and~\ref{tab:ablation_policy} report verifier quality and policy success, respectively.
By default, NeuRobot uses initial, intermediate, and terminal frames, double trajectory-level verification, and Qwen3.5-4B for both VLM roles.

\begin{table}[t]
\caption{
\bffont{Verification quality ablation (\%, $\uparrow$).} Experiments use OpenVLA-OFT in RoboTwin. PPV and NPV denote positive and negative predictive values. Positive/negative denote successful/failed trajectories; overall recall averages the two class recalls. \bffont{Bold} marks the best in each column.
% \textbf{Verification quality under evidence and query ablations (\%, $\uparrow$).} Experiments use OpenVLA-OFT on RoboTwin's \emph{place empty cup} task. The full configuration is the shared reference. Positive and negative denote successful and failed trajectories. Positive predictive value (PPV) is $\mathrm{TP}/(\mathrm{TP}+\mathrm{FP})$; negative predictive value (NPV) is $\mathrm{TN}/(\mathrm{TN}+\mathrm{FN})$. \textbf{Bold} marks the best value in each column.
}
\label{tab:ablation_verifier}
\centering
\begingroup
\footnotesize
\setlength{\tabcolsep}{1.5pt}
\renewcommand{\arraystretch}{1.12}
% Source: verifier-input and verification-strategy screenshots, 2026-10-28.
% Values are already percentages. No seed-level uncertainty was supplied for these diagnostics.
% Author-confirmed definitions: positive_accuracy is PPV; negative_accuracy is NPV.
\begin{tabular*}{\linewidth}{@{\extracolsep{\fill}}lcccccc@{}}
\toprule
\multirow{2}{*}{Configuration} & \multicolumn{2}{c}{Predictive value} & \multirow{2}{*}{Accuracy} & \multicolumn{3}{c}{Recall}\\
\cmidrule(lr){2-3}\cmidrule(lr){5-7}
& PPV & NPV & & Positive & Negative & Overall\\
\midrule
\makecell[l]{Terminal Frame} & 74.44 & 50.84 & 62.10 & 58.02 & 68.54 & 63.28\\
\makecell[l]{Initial + Terminal} & 78.11 & 47.78 & 62.31 & 57.91 & 70.35 & 64.13\\
\makecell[l]{Single Query} & 78.40 & 42.91 & 61.54 & 60.27 & 64.26 & 62.27\\
\midrule
\noalign{\begingroup\color[HTML]{d4cbe3}\hrule width\linewidth height0pt depth\dimexpr\ht\csname @arstrutbox\endcsname+\dp\csname @arstrutbox\endcsname\relax\kern-\dimexpr\ht\csname @arstrutbox\endcsname+\dp\csname @arstrutbox\endcsname\relax\endgroup}
\bffont{\method} & \bffont{83.23} & \bffont{51.14} & \bffont{68.45} & \bffont{66.62} & \bffont{72.24} & \bffont{69.43}\\
\bottomrule
\end{tabular*}
\endgroup
\par
% \vspace{-6pt}
\end{table}

\begin{table}[t]
\caption{\bffont{Policy success rates under ablations (\%, $\uparrow$).} All results use OpenVLA-OFT in RoboTwin. Values under standard and open-ended instructions are mean $\pm$ standard deviation; Avg. summarizes the two instruction settings. \bffont{Bold} is the highest mean.
% \bffont{Downstream policy success under ablation.} We report success rates (\%, $\uparrow$) for OpenVLA-OFT on RoboTwin's \textit{place empty cup} task. Standard and Open-ended show mean $\pm$ standard deviation over three seeds; Avg. is the mean across instruction settings. VLM ablations replace the default Qwen3.5-4B in both proposer and verifier. \bffont{Bold} marks the highest mean.
}
\label{tab:ablation_policy}
\centering
\begingroup
\footnotesize
\setlength{\tabcolsep}{1.5pt}
\renewcommand{\arraystretch}{1.12}
% Source: all three uploaded ablation screenshots, 2026-10-28.
% Rates and SDs are converted from fractions to percentages; supplied averages are preserved.
% Author-confirmed checkpoints and scope: both proposer and verifier are replaced.
\begin{tabular*}{\linewidth}{@{\extracolsep{\fill}}llccc@{}}
\toprule
Comparison & Configuration & Standard & Open-ended & Avg.\\
\midrule
\multirow{2}{*}{\makecell[l]{Temporal\\Evidence}} & \makecell[l]{Terminal Frame} & \sr{70.83}{1.33} & \sr{67.36}{1.35} & 69.10\\
& \makecell[l]{Initial + Terminal} & \sr{77.34}{2.30} & \sr{74.31}{1.97} & 75.82\\
\midrule
\multirow{2}{*}{\makecell[l]{Verification\\Strategy}} & \makecell[l]{Single Query} & \sr{75.00}{3.98} & \sr{73.84}{1.82} & 74.42\\
& \makecell[l]{Chunk Level} & \sr{68.49}{4.15} & \sr{66.90}{1.86} & 67.69\\
\midrule
\multirow{2}{*}{\makecell[l]{VLM\\Choice}} & \makecell[l]{Qwen3-VL-4B-Instruct} & \sr{69.79}{3.15} & \sr{64.73}{2.97} & 67.26\\
& Qwen3.5-2B & \sr{73.70}{2.58} & \sr{70.02}{2.77} & 71.86\\
\midrule
\noalign{\begingroup\color[HTML]{d4cbe3}\hrule width\linewidth height0pt depth\dimexpr\ht\csname @arstrutbox\endcsname+\dp\csname @arstrutbox\endcsname\relax\kern-\dimexpr\ht\csname @arstrutbox\endcsname+\dp\csname @arstrutbox\endcsname\relax\endgroup}
\multicolumn{2}{l}{\bffont{\method }} & \sr{\bffont{79.43}}{2.42} & \sr{\bffont{78.36}}{0.66} & \bffont{78.89}\\
\bottomrule
\end{tabular*}
\par
% \vspace{-15pt}
% \parbox{\linewidth}{\raggedright\footnotesize Exact Checkpoints:~ \texttt{Qwen/Qwen3.5-4B} (default), \texttt{Qwen/Qwen3-VL-4B-Instruct}, and \texttt{Qwen/Qwen3.5-2B}. Aggregate Std. is omitted because the per-seed aggregate result was not supplied.}
\endgroup
\end{table}

\noindent\bffont{Temporal evidence.}
To test whether process observations provide better evidence of completion, we compare three temporal inputs. Initial, intermediate, and terminal frames yield 78.89\% average policy success, versus 69.10\% with the terminal frame alone and 75.82\% with both endpoints.
Intermediate frames expose task-relevant interactions and state changes omitted by endpoint images, helping the verifier distinguish partial progress from completed execution.

\noindent\bffont{Double verification.}
To analyze the influence of unreliable reward labels, we compare a single query with two queries using the same input, retaining only agreeing judgments.
Double verification raises PPV from 78.40\% to 83.23\%, while policy success increases from 74.42\% to 78.89\%.
The higher PPV indicates a lower fraction of false positives among accepted successes, limiting erroneous rewards that could reinforce failed attempts.

\noindent\bffont{Verification granularity.}
To test how the verification granularity affects learning, we compare chunk-level and trajectory-level judgments. 
Trajectory-level verification improves average success from 67.69\% to 78.89\%, a gain of 11.20\%. Chunk-level verification might accept intermediate false positives, corrupting the trajectory score for GPRO reinforcement learning. In contrast, assessing the complete attempt provides a stronger basis.
% A premature chunk-level success judgment can corrupt the rollout score; GRPO shares the resulting group-relative advantage across valid action steps, potentially reinforcing incomplete behavior.
% Reviewing intermediate events in the context of the overall outcome provides a global check against misleading local cues, aligning the verification unit with GRPO's trajectory-level learning signal.

% To test how the timing of verification affects learning, we compare chunk-level and trajectory-level judgments. Trajectory-level verification raises average success from 67.69\% to 78.89\% (+11.20 percentage points). Under GRPO, an accepted intermediate false positive can raise a failed rollout's score above its group mean, assigning positive advantage to its valid steps. Assessing the complete attempt provides a stronger basis for distinguishing task completion from partial progress.

\noindent\bffont{VLM choice.}
To examine dependence on the shared VLM, we replace the backbone for both proposer and verifier, while retaining the policy backbone.
The 4B variant improves over 2B within Qwen3.5, while Qwen3.5-2B outperforms Qwen3-VL-4B, indicating that both model family and scale matter.
We adopt locally deployed Qwen3.5-4B as a practical balance between downstream performance and training cost.

\FloatBarrier
\section{Conclusion}

We presented \method, an autonomous practice paradigm that couples task discovery and trajectory-level verification with robot policy learning. Its propose–act–verify–improve cognitive loop pairs a shared frozen VLM with an evolving policy, enabling the policy to internalize the verifiable experience through reinforcement learning in simulation or success-filtered fine-tuning in the real world. 
Experiments on ManiSkill, RoboTwin, and the real robot show gains across policy architectures, extending to open-ended instructions and OOD scenes.
These findings mark a step toward embodied recursive self-improvement, motivating future robots that autonomously discover practice tasks and improve their manipulation policies through experience.

% \subsection*{Ethics statement}

% Autonomous physical practice raises safety and accountability concerns because erroneous task proposals or false-positive verification may reinforce unsafe behavior.
% We restrict experiments to controlled workspaces, exclude tasks involving people, fragile objects, harmful substances, or irreversible actions, and retain conventional hardware safety limits and emergency stops.
% The proposed verifier is a training signal rather than a safety certificate; deployment in open environments would require independent safety monitoring and human oversight.

% \subsection*{Reproducibility statement}

% The final release will include role prompts, parser schemas, task dictionaries, environment randomization and split definitions, rollout and filtering code, policy-update configurations, verifier audit labels, and per-seed evaluation episodes.
% Appendices~\ref{app:algorithm}--\ref{app:implementation} specify the closed-loop algorithm, prompts, task splits, ablations, and reporting protocol.
% Simulator oracles used for evaluation are separated in code from the training interface.

\section*{Acknowledgments}
We thank \href{https://research.nvidia.com/person/haozhe-liu}{Haozhe Liu} of NVIDIA Research in Singapore for sharing his insights.
The work he and his colleagues presented in \href{https://arxiv.org/abs/2604.06425}{\emph{Neural Computers}} helped inspire \method.

{
  \small
  \bibliographystyle{ieeenat_fullname}
  \bibliography{main}
}

% Taller appendix pages accommodate pairs of full-width illustrations.
\newgeometry{left=2.5cm,right=2.5cm,top=1.25cm,bottom=1.25cm,footskip=0.65cm}
\appendix
\setlength{\floatsep}{5pt plus 1pt minus 1pt}
\setlength{\intextsep}{5pt plus 1pt minus 1pt}
\setlength{\textfloatsep}{8pt plus 2pt minus 1pt}
\captionsetup[figure]{font=small,skip=4pt}
\begin{center}
  \includegraphics[height=1.1cm]{\methodlogofile}\par
  \smallskip
  {\Large\teamtitlefont\bfseries\color{titlecolor}\papertitle\par}
  \medskip
  {\Large\teamtitlefont\color{teamred}Appendix\par}
\end{center}
\section{Autonomous Practice Loop Algorithm}
\label{app:algorithm}

\newcommand{\keepsr}[2]{#1\ensuremath{\,{\scriptstyle\pm#2}}}

Algorithm \ref{alg:autonomous_practice} summarizes the propose-act-verify-improve loop. The policy executes the proposed task, and the verifier assesses its completion from visual trajectory evidence. Agreed judgments supply rewards in simulation and select trajectories are used for imitation in the real world.

\begin{center}
\begin{minipage}{\linewidth}
\small
\newcounter{practicealgorithm}
\refstepcounter{practicealgorithm}\label{alg:autonomous_practice}
\hrule height 0.8pt
\smallskip
\bffont{Algorithm \thepracticealgorithm}\quad Autonomous practice with \method\par
\smallskip\hrule\smallskip
\bffont{Input}\quad Current policy $\pi_\theta$, practice environment $\mathcal{E}$, goal prompt, and a frozen VLM serving as proposer and verifier.\par
\bffont{Output}\quad Improved policy.\par
\begin{enumerate}[label=\arabic*.,leftmargin=1.4em,itemsep=2pt,topsep=4pt,parsep=0pt]
  \item \bffont{Propose.} Given the initial scene observation and goal prompt, obtain a concrete task instruction $g$ from the proposer.
  \item \bffont{Act.} Execute $\pi_\theta$ conditioned on $g$ and record the trajectory $\tau$. In simulation, collect a group of rollouts for $g$ from the same initial scene.
  \item \bffont{Verify.} Query the verifier twice for $g$, using identical ordered frames covering the initial, intermediate, and final states. Assign \textsc{success} for two \emph{yes} responses, \textsc{failure} for two \emph{no} responses, and \textsc{uncertain} otherwise.
  \item \bffont{Update the policy.}\par
    \textit{Simulation.} Within each scene-task group, normalize rewards (1 for success, 0 for failure) over agreed outcomes. Exclude \textsc{uncertain} rollouts from the reward mean and standard deviation, and assign them zero advantage. Groups with no agreed outcomes or no reward variation also receive zero advantage. Update $\pi_\theta$ with clipped GRPO and repeat practice.\par     
    \textit{Real robot.} Fine-tune $\pi_\theta$ offline on valid \textsc{success} trajectories using the recorded observations, instructions, and executed action chunks.
\end{enumerate}
\hrule height 0.8pt
\end{minipage}
\end{center}

\section{Proposer and Verifier Prompt Examples}
\label{app:proposer_verifier}

We provide examples of the role prompts used for task proposal and trajectory verification. 

\begingroup
\newcommand{\promptgroup}[1]{%
  \par\addvspace{6pt}\noindent\bffont{#1}\par\nobreak\addvspace{6pt}}
\newsavebox{\rolepromptbody}
\newenvironment{roleprompt}[1]{%
  \par\addvspace{5pt}%
  \noindent\begin{minipage}{\linewidth}%
  \setlength{\parskip}{0pt}%
  \if\relax\detokenize{#1}\relax\else
    \noindent{\small\bfseries #1}\par\nobreak\vspace{2pt}%
  \fi
  \begin{lrbox}{\rolepromptbody}%
  \begin{minipage}{\dimexpr\linewidth-12.3pt\relax}%
  \footnotesize\usefont{OT1}{cmtt}{m}{n}\raggedright\setlength{\parindent}{0pt}%
  \setlength{\parskip}{0pt}\noindent\ignorespaces
}{%
  \par\end{minipage}\end{lrbox}%
  \noindent\tikz{\node[fill=accentblue!7,draw=accentblue!18,line width=.3pt,
    rounded corners=3pt,inner xsep=6pt,inner ysep=4pt,outer sep=0pt]
    {\usebox{\rolepromptbody}};}\par
  \end{minipage}\par}
\newcommand{\promptline}[1]{\detokenize{#1}\par}
\newcommand{\vocabrow}[1]{{\leftskip=1em\relax\promptline{#1}}}
\newcommand{\promptslot}[1]{{\usefont{OT1}{cmtt}{m}{n}\detokenize{#1}}}

\subsection{Scene-Grounded Proposer}

The proposer converts the initial scene and a goal into executable task instructions. In simulation, a single frozen Qwen3.5-4B serves as the proposer. On the real robot platform (Figure ~\ref{fig:real_setup}), we use a local Qwen service or the Codex agentic backend as the proposer. 

% The proposer turns a goal and an image of the initial scene into an instruction that both the policy and the verifier use (Figs.~\ref{fig:overview} and~\ref{fig:architecture}). In simulation, a single frozen Qwen3.5-4B serves both roles under distinct prompts. On the Piper platform (Fig.~\ref{fig:real_setup}), each role can independently use a local Qwen service or the Codex agentic backend. 

\promptgroup{(1) Real robot} 
\begin{roleprompt}{Single-step manipulation prompt:}
\promptline{Observe the image and propose one task. Choose just one concrete step that the single-arm robot can perform now. Use only visible objects.}
\promptline{Return JSON with "task" containing the complete task instruction in English. Return {"task": null} if there is no task to perform.}
\end{roleprompt}

\begin{roleprompt}{Sorting manipulation prompt:}
\promptline{Observe the image and propose a complete sorting task as brief ordered steps. Choose category destinations from the image unless they are explicitly provided.}
\promptline{Return only the requested JSON, or a null task if none is feasible. Do not use tools, inspect files, or execute commands.}
\end{roleprompt}

% \begin{roleprompt}{Laboratory manipulation prompt:}
% \promptline{Observe the image, analyze whether an object has content, then propose single-arm tasks of pouring in a short sentence within 8 words.}
% \promptline{Return JSON {"tasks": ["..."]}, or {"tasks": []} if none are feasible.}
% \end{roleprompt}
\begin{roleprompt}{Laboratory manipulation prompt:}
\promptline{Observe the image, analyze whether an object has content, then propose a single-arm task of pouring in a short sentence within 8 words.}
\promptline{Return JSON {"tasks": ["..."]}, or {"tasks": []} if none are feasible.}
\end{roleprompt}

\promptgroup{(2) Simulation} 

\begin{roleprompt}{ManiSkill system prompt:}
\promptline{You are a Task Proposer for a robot arm. Return strict JSON only (no markdown, no extra text). Use provided vocab exactly, keep tasks grounded, avoid duplicates, and return at most <<MAX_TASK_INSTRUCTIONS>> tasks.}
\promptline{Schema:}
\promptline{{ "status": "ok" | "reject", "tasks": ["..."] }}
\promptline{Use status="reject" when no valid task can be formed.}
\end{roleprompt}

\begin{roleprompt}{ManiSkill user prompt:}
\promptline{Use ONLY the following fixed vocabulary. All strings must match EXACTLY (case/spacing).}
\promptline{vocab.manipulable = <<VOCAB_MANIPULABLE>>}
% \promptline{vocab.support = <<VOCAB_SUPPORT>><<VOCAB_TABLE_BLOCK>>}
\promptline{vocab.support = <<VOCAB_SUPPORT>>}
\promptline{vocab.manipulation = <<VOCAB_MANIPULATION_SHUFFLED>>}
\promptline{Return at most <<MAX_TASK_INSTRUCTIONS>> executable instructions in tasks. Keep output compact. Directly generate ONLY JSON output WITHOUT ANY THINKING. /no_think}
\end{roleprompt}

% \begin{roleprompt}{RoboTwin system message}
% \promptline{You are a Task Proposer for a manipulation scene. Return strict JSON only (no markdown, no extra text). Use provided vocab exactly, keep tasks grounded, avoid duplicates, and return at most <<MAX_TASK_INSTRUCTIONS>> tasks.}
% \promptline{Schema:}
% \promptline{{ "status": "ok" | "reject", "tasks": ["..."] }}
% \promptline{Use status="reject" when no valid task can be formed.}
% \end{roleprompt}

% \begin{roleprompt}{RoboTwin user message}
% \promptline{Use ONLY the following fixed RobotTwin vocabulary. All strings must match EXACTLY (case/spacing).}
% \promptline{vocab.manipulation = <<VOCAB_MANIPULATION_SHUFFLED>>}
% \promptline{vocab.manipulable = <<VOCAB_MANIPULABLE>>}
% \promptline{vocab.support = <<VOCAB_SUPPORT>>}
% \promptline{<<VOCAB_ARM_BLOCK>>}
% \promptline{Return at most <<MAX_TASK_INSTRUCTIONS>> executable instructions in tasks.}
% \promptline{Each instruction must instantiate one vocab.manipulation template using only visible candidates from the listed slots.}
% \promptline{Use $MANIPULABLE$, $SUPPORT$, and $ARM$ only as internal template slots; never include slot names or placeholders in the final instruction.}
% \promptline{If no listed template can be grounded in the image, return status="reject".}
% \promptline{Output STRICT JSON only with this schema:}
% \promptline{{ "status": "ok" | "reject", "tasks": ["..."] }}
% \promptline{Directly generate ONLY JSON output WITHOUT ANY THINKING. /no_think}
% \end{roleprompt}

\promptgroup{(3) Dictionary for ManiSkill}

\begin{roleprompt}{}
\char123\par
\hspace{1em}\# \$C\$ is a placeholder for "manipulable" object\\
\hspace{1em}\# \$P\$ is a placeholder for "support" object\\
\vocabrow{"manipulation": ["put $C$ on $P$", "Place the $C$ on the $P$", ...],}
\vocabrow{"manipulable": ["carrot", "kitchen shovel", "bread", ...],}
\vocabrow{"support": ["plate", "cloth", "carpet", ...],}
% \vocabrow{"table": ["table", "blue plastic table", "TV cabinet", ...]}
\char125\par
\end{roleprompt}

% \begin{roleprompt}{RoboTwin (hammer and block)}
% \char123\par
% \vocabrow{"manipulation": ["Pick $MANIPULABLE$ and strike the $SUPPORT$.", "Lift $MANIPULABLE$ using $ARM$ to hit the $SUPPORT$.", ...],}
% \vocabrow{"manipulable": ["the silver hammer", "the hammer for nails", ...],}
% \vocabrow{"support": ["block"],}
% \vocabrow{"arm": ["the left arm", "the right arm"]}
% \char125\par
% \end{roleprompt}

\subsection{Completion-Aware Verifier}

The verifier assesses task completion against the original instruction using chronological rollout frames. 

\begin{roleprompt}{Prompt:}
\promptline{Review the chronological images and determine whether the task was fully and correctly completed. Partial completion does not count as success. If the evidence is insufficient, return "unknown". Return JSON only with "decision": "yes", "no", or "unknown", and "reason": a brief explanation based on visible evidence.}
\end{roleprompt}

\endgroup

\section{Evaluation Details}
\label{app:eval}

\noindent\bffont{Simulation.}
For each evaluation seed, we sample 128 scenes per RoboTwin task and 48 scenes per ManiSkill setting.
In RoboTwin, we combine up to three task templates with up to three descriptions of the same object to obtain at most nine instructions per scene.
In ManiSkill, up to five templates use the target object's name from the vocabulary.

\noindent\bffont{Verifier Evaluation.} For Table \ref{tab:ablation_verifier}, we compare verifier judgments with simulator outcomes.
Positive and negative predictive values (PPV and NPV) are defined below.
Accuracy is the fraction of correct judgments.
Success and failure recall measure the fraction correctly identified within each simulator-labeled group; overall recall is their mean.
\begin{equation}
\begin{aligned}
\mathrm{PPV}
&= \frac{\#\,\text{correct success predictions}}
        {\#\,\text{success predictions}}, \\[4pt]
\mathrm{NPV}
&= \frac{\#\,\text{correct failure predictions}}
        {\#\,\text{failure predictions}}.
\end{aligned}
\end{equation}

\noindent\bffont{Real Robot.}
For the eight tasks in Table \ref{tab:real}, each policy is evaluated on 134 trials, with 15 per fruit, 25 per laboratory task, and 13 per sorting condition (two, three, or four objects).
For out-of-distribution (OOD) evaluation (Figure \ref{fig:ood_scenes}), we conduct 60 trials per policy, with 15 trials under each of the four conditions.
Human assessment of task completion is used solely to compute the reported real-robot success rates.

\begin{samepage}
\section{Ablation on Uncertain Sample Handling}

Under both instruction settings, full \method achieves the highest mean success rate, followed by \emph{Keep} and Base (Table~\ref{tab:uncertain_keep_sup}). \emph{Keep} includes \uncertain rollouts in group reward normalization using the midpoint reward (\(0.5\)), so unresolved outcomes can influence the advantages of other rollouts in the group. \method assigns uncertain rollouts zero advantage and normalizes rewards over agreed successes and failures alone. This lets the policy learn from resolved outcomes without assigning credit to attempts the verifier could not judge.
\par
\end{samepage}

\begin{table}[H]
\centering
\setlength{\tabcolsep}{1.5pt}
\renewcommand{\arraystretch}{1.25}
\caption{\bffont{In-domain ManiSkill success rates (\%) for OpenVLA.} Values are means \(\pm\) standard deviations over three evaluation seeds. Base and full \method results are from Table~\ref{tab:maniskill}.}
\label{tab:uncertain_keep_sup}
\small
\begin{tabular*}{\linewidth}{@{\extracolsep{\fill}}lcc@{}}
\toprule
Method & Standard & Open-ended \\
\midrule
Base                   & \keepsr{54.86}{6.87}          & \keepsr{32.78}{2.83} \\
\method (Keep)         & \keepsr{57.64}{6.44}          & \keepsr{38.47}{3.57} \\
% \rowcolor[HTML]{d4cbe3}
\bffont{\method (full)} & \keepsr{\bffont{68.75}}{4.50} & \keepsr{\bffont{46.67}}{3.02} \\
\bottomrule
\end{tabular*}
\end{table}

\section{Real-World Autonomous Practice}

Figures \ref{fig:single-step_loop_sup}, \ref{fig:sorting_loop_sup}, and \ref{fig:chemistry_loop_sup} illustrate the real-world autonomous practice loop.
Here, a vague goal conveys the user's manipulation intent through
a role prompt while leaving scene-specific choices unresolved.
Across the three settings, the prompts provide increasingly specific guidance, from single-step manipulation to sorting and laboratory manipulation (Appendix~\ref{app:proposer_verifier}).
The proposer grounds this intent in the initial observation to generate an executable instruction $g$.
The policy executes $g$, and the verifier assesses the resulting
trajectory against the same instruction using chronological frames.
Trajectories accepted as successful provide training examples pairing observations and $g$ with recorded action chunks for offline flow-matching SFT.
The updated policy is then used for a subsequent practice round.

% Number panels in citation order before arranging them on the figure pages.
\newcommand{\storesuppfigure}[3]{%
  \newsavebox{#1}%
  \begin{lrbox}{#1}%
    \begin{minipage}[t]{#2}
      \vspace{0pt}\centering
      \captionsetup{type=figure}%
      #3%
    \end{minipage}%
  \end{lrbox}}

\storesuppfigure{\singleStepLoopPanel}{.92\textwidth}{%
  \includegraphics[width=\linewidth]{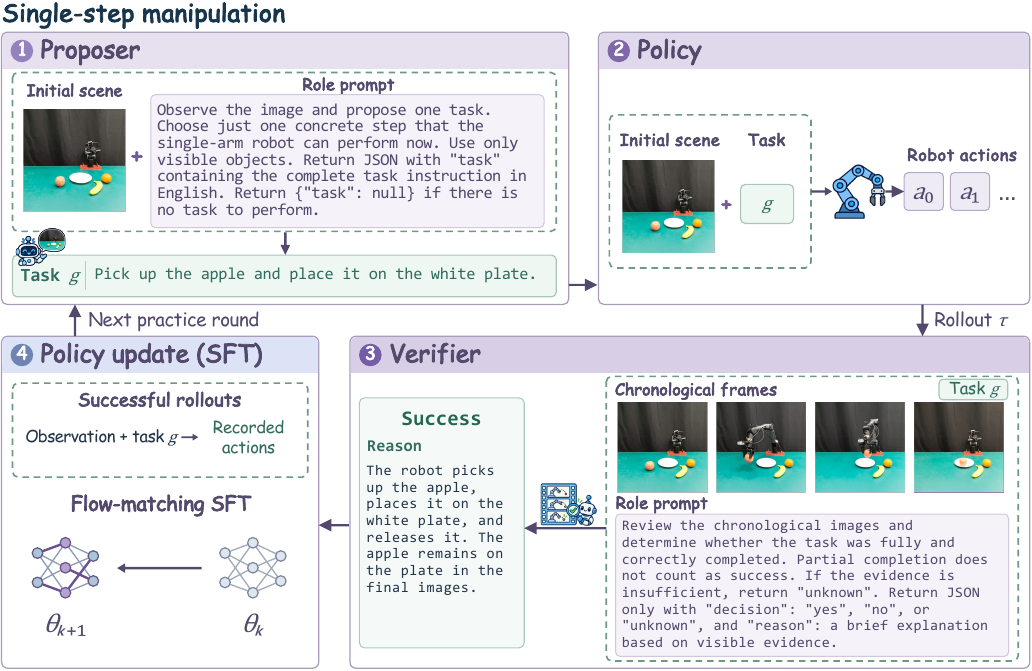}
  \caption{\bffont{Real-world single-step autonomous practice loop.}}
  \label{fig:single-step_loop_sup}
}

\storesuppfigure{\sortingLoopPanel}{.92\textwidth}{%
  \includegraphics[width=\linewidth]{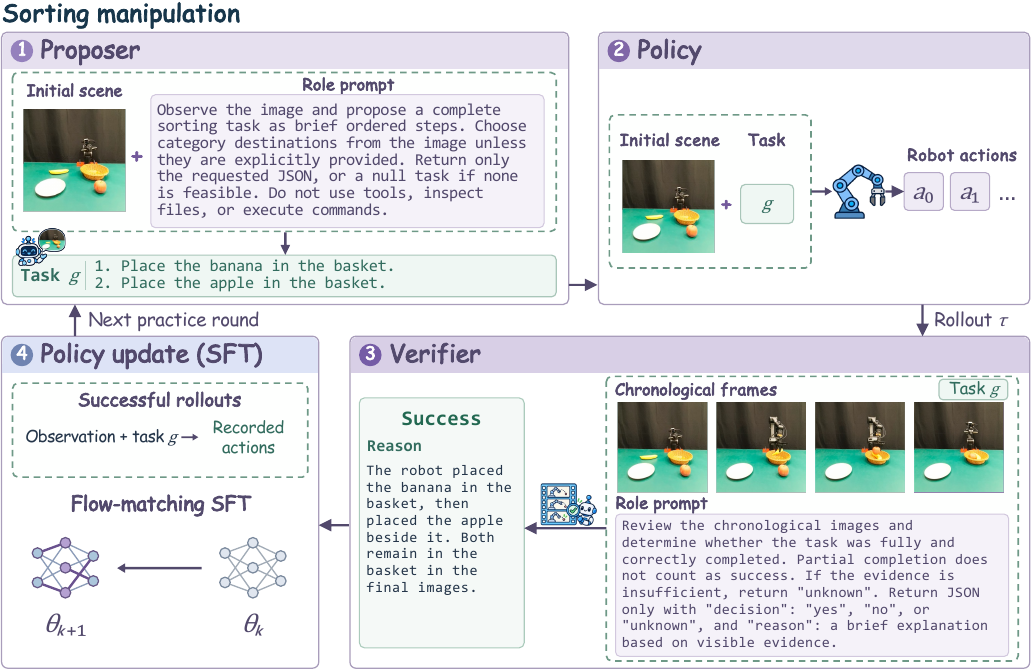}
  \caption{\bffont{Real-world sorting autonomous practice loop.}}
  \label{fig:sorting_loop_sup}
}

\storesuppfigure{\labLoopPanel}{.92\textwidth}{%
  \includegraphics[width=\linewidth]{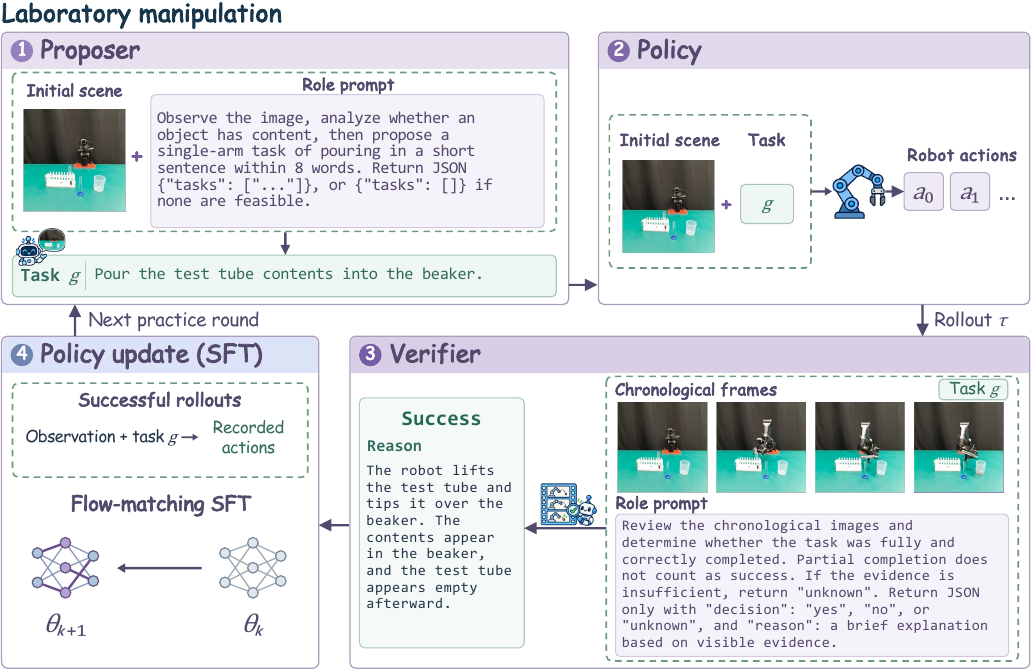}
  \caption{\bffont{Real-world laboratory autonomous practice loop.}}
  \label{fig:chemistry_loop_sup}
}

% \section{Self-evolution loop}

% vague degree order

% 3 cases (visualization)

\section{Qualitative Results}

\subsection{Real-World Scene Diversity}

Figures \ref{fig:real_pnp_sup},
\ref{fig:real_sorting_sup}, \ref{fig:real_chem_sup}, and \ref{fig:ood_scenes_sup} illustrate the diversity of real-world scenes in our
experiments, covering single-step manipulation, object sorting,
laboratory manipulation, and OOD conditions, respectively.
These qualitative examples complement the quantitative evaluation in Section \ref{subsec: real_world_exp}
by visualizing variations in object identities, receiving containers,
and instance counts.

% \subsubsection{Single-step Manipulation}

\storesuppfigure{\singleStepScenesPanel}{.485\textwidth}{%
  \includegraphics[width=\linewidth]{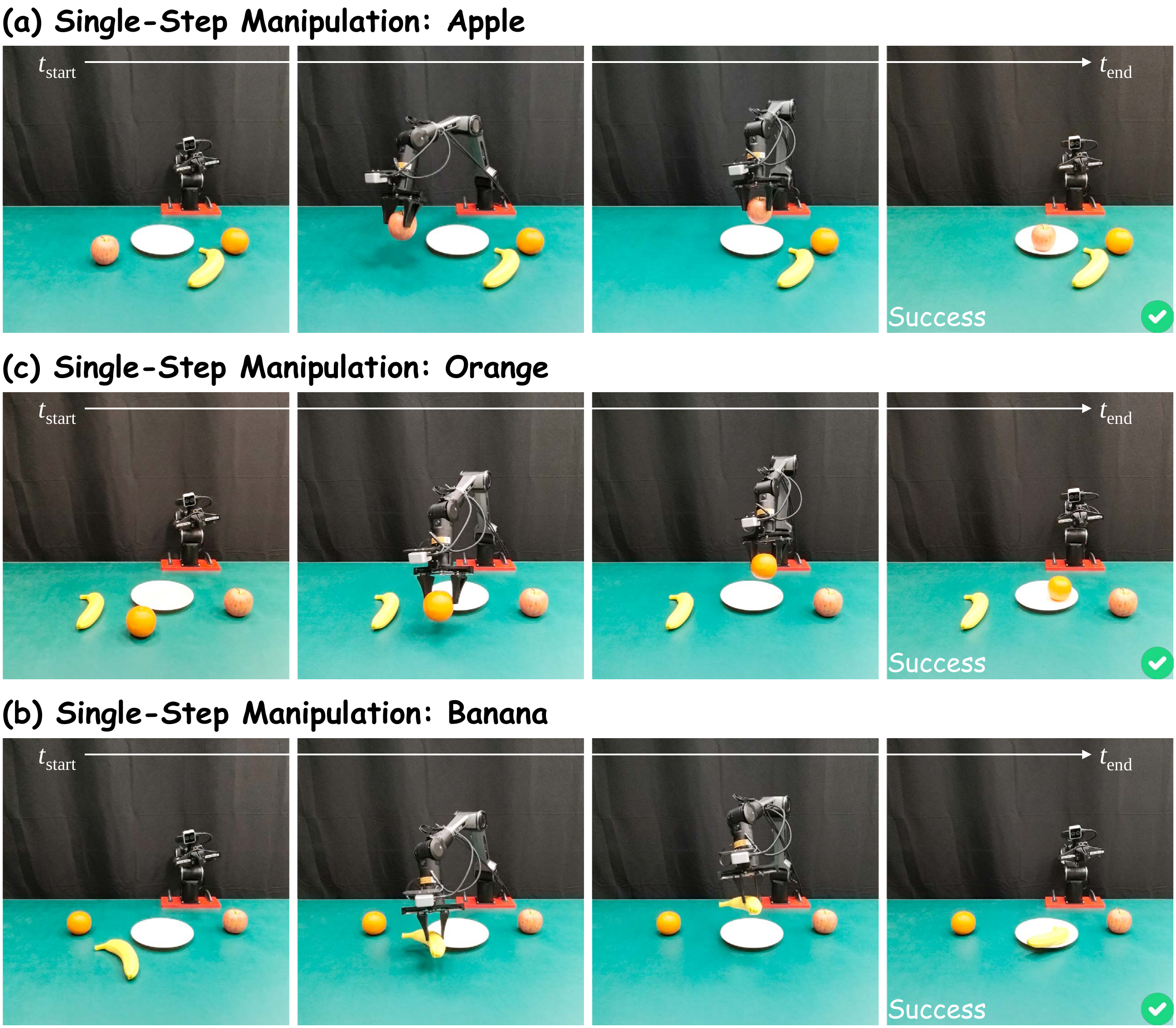}
  \caption{\bffont{Real-world single-step manipulation scenes.}}
  \label{fig:real_pnp_sup}
}

% \subsubsection{Sorting Manipulation}

\storesuppfigure{\sortingScenesPanel}{.485\textwidth}{%
  \includegraphics[width=\linewidth]{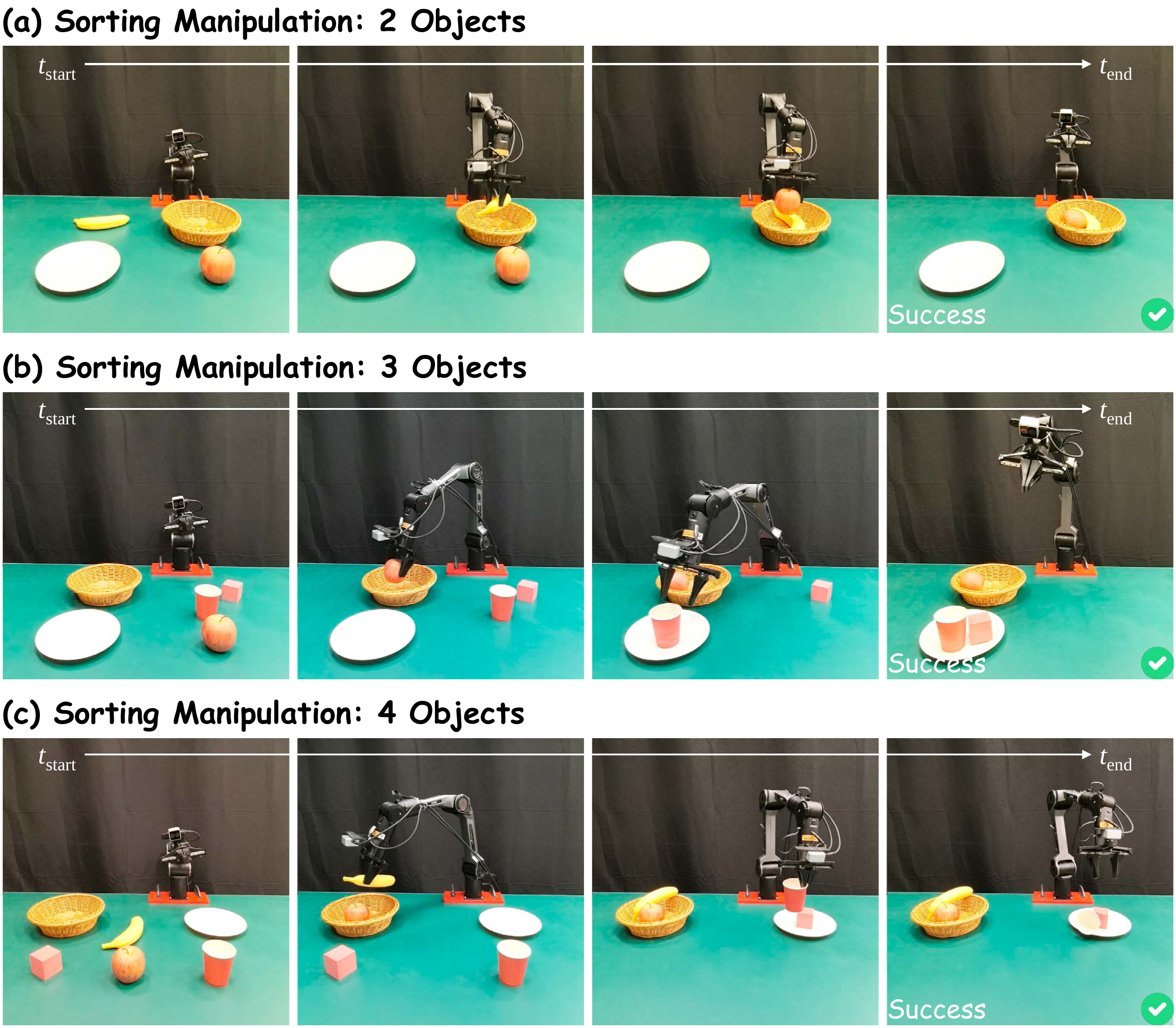}
  \caption{\bffont{Real-world sorting manipulation scenes.}}
  \label{fig:real_sorting_sup}
}

% \subsubsection{Laboratory Manipulation}

\storesuppfigure{\labScenesPanel}{.68\textwidth}{%
  \includegraphics[width=\linewidth]{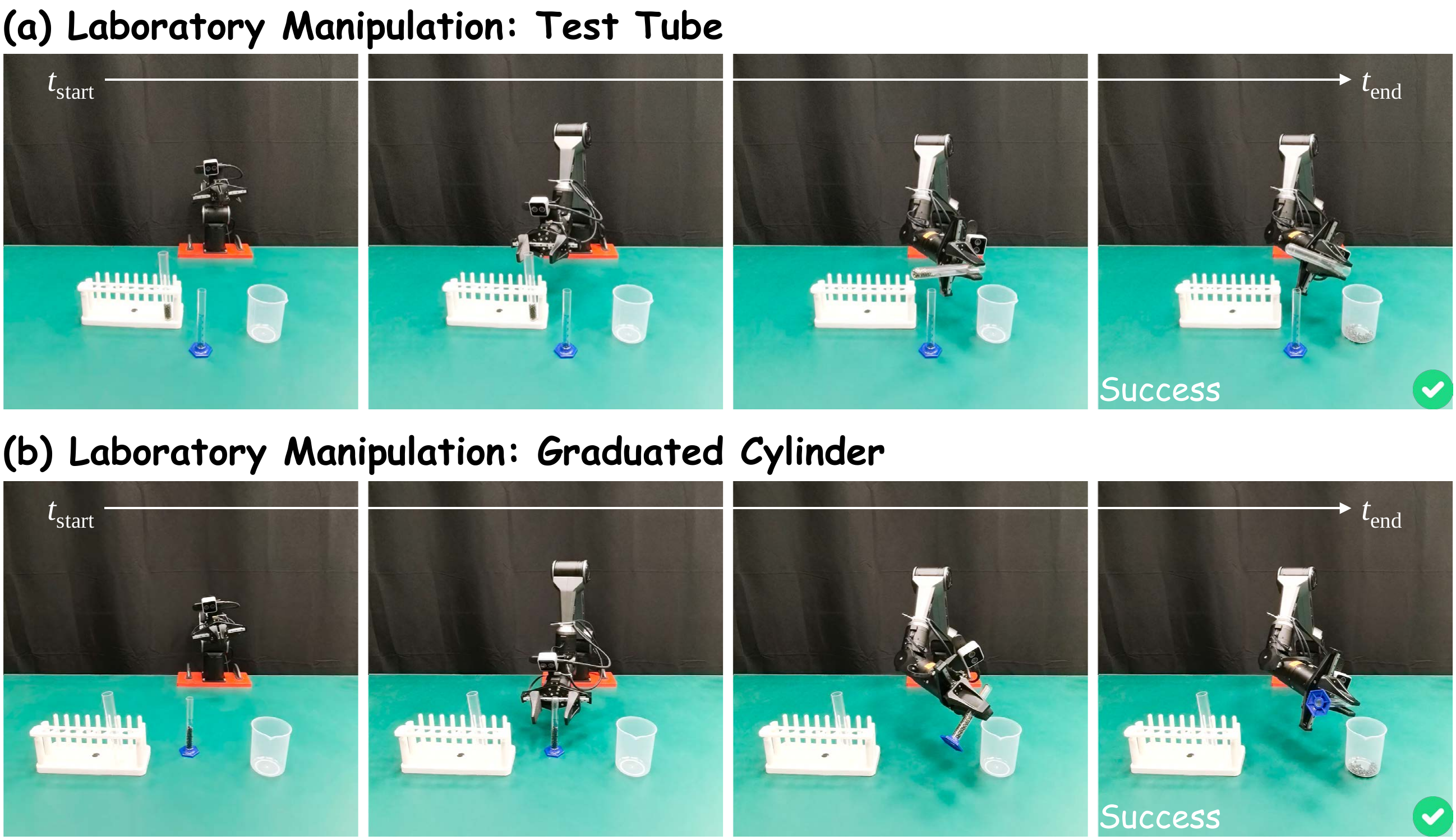}
  \caption{\bffont{Real-world laboratory manipulation scenes.}}
  \label{fig:real_chem_sup}
}

% \subsubsection{Out-of-distribution Manipulation}

\storesuppfigure{\oodScenesPanel}{.68\textwidth}{%
  \includegraphics[width=\linewidth]{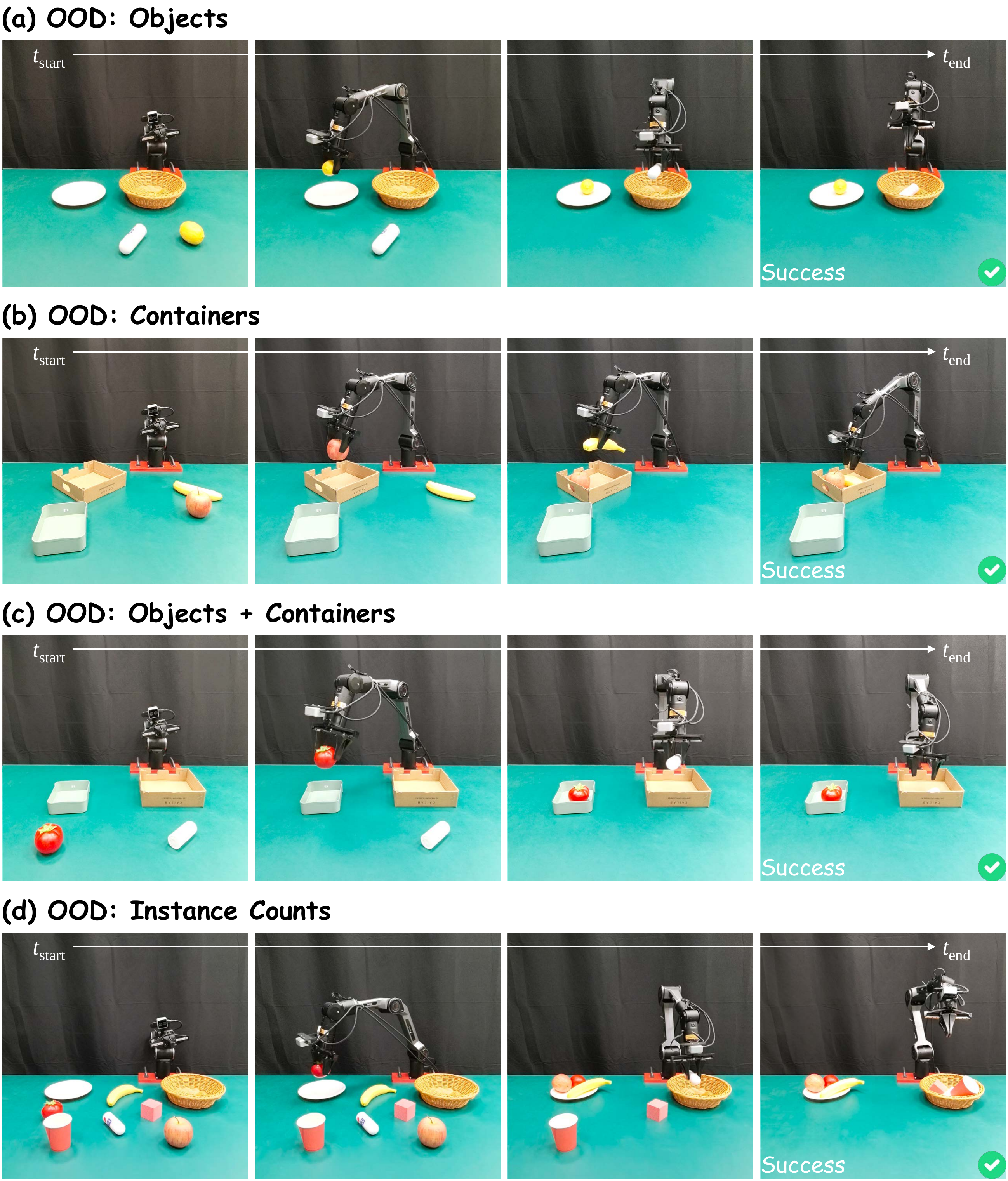}
  \caption{\bffont{Real-world OOD manipulation scenes.}}
  \label{fig:ood_scenes_sup}
}

% Place the supplementary figures in reading order, left to right within a row.
\begin{figure}[p]
  \centering
  \usebox{\singleStepLoopPanel}\par\vspace{10pt}
  \usebox{\sortingLoopPanel}
\end{figure}

\begin{figure}[p]
  \centering
  \vspace*{12pt}%
  \usebox{\labLoopPanel}\par\vspace{26pt}
  \makebox[\textwidth][c]{%
    \usebox{\singleStepScenesPanel}\hfill
    \usebox{\sortingScenesPanel}}
\end{figure}

\begin{figure}[p]
  \centering
  \usebox{\labScenesPanel}\par\vspace{14pt}
  \usebox{\oodScenesPanel}
\end{figure}

\subsection{Before and After Evolution}

\begin{figure}[p]
  \centering
  \includegraphics[width=\linewidth]{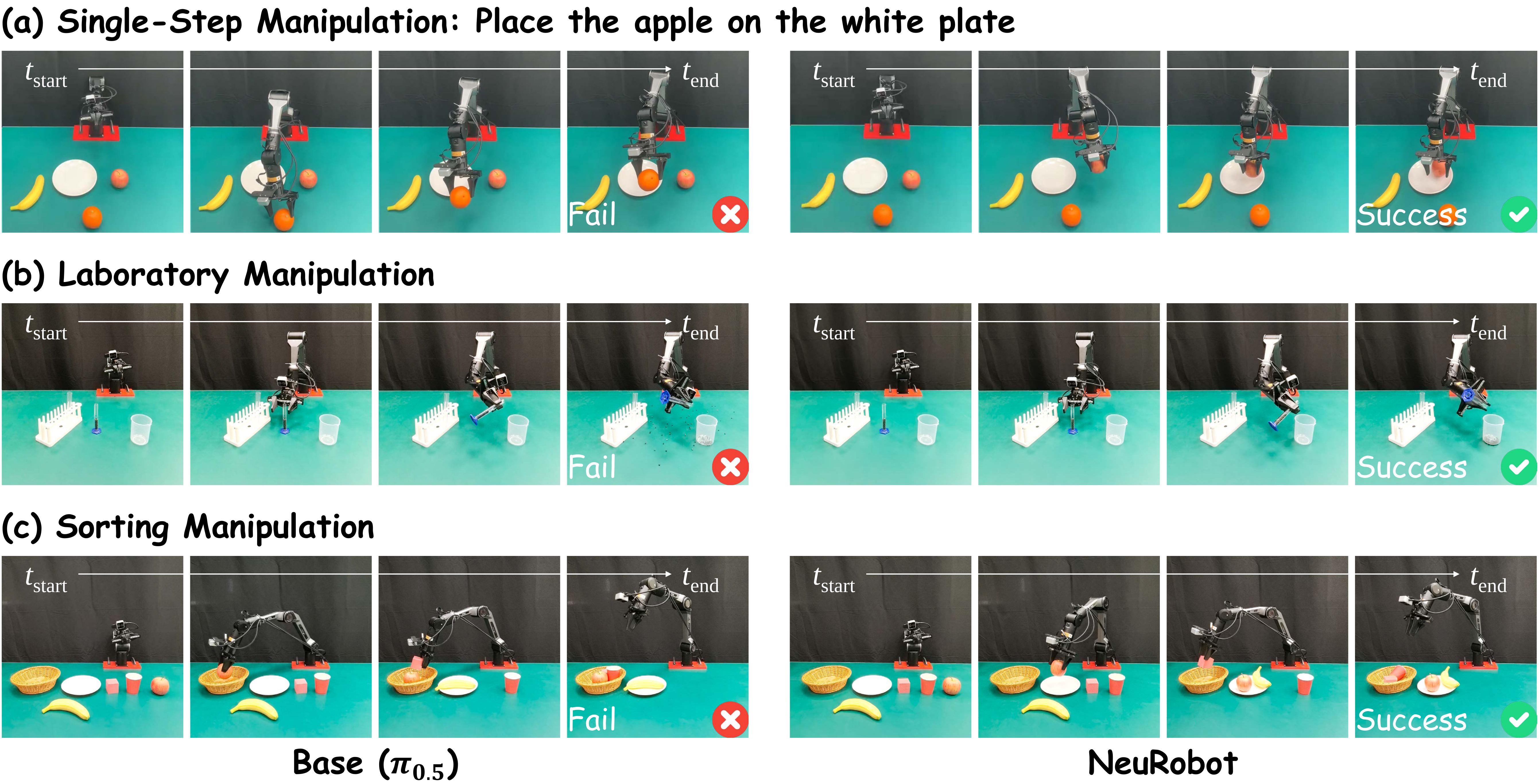}
  \caption{\bffont{Qualitative comparisons between base model ($\pi_{0.5}$) and NeuRobot on real-world scenes.}}
  \label{fig:comparative_realworld_sup}
\end{figure}

\begin{figure}[p]
  \centering
  \includegraphics[width=\linewidth]{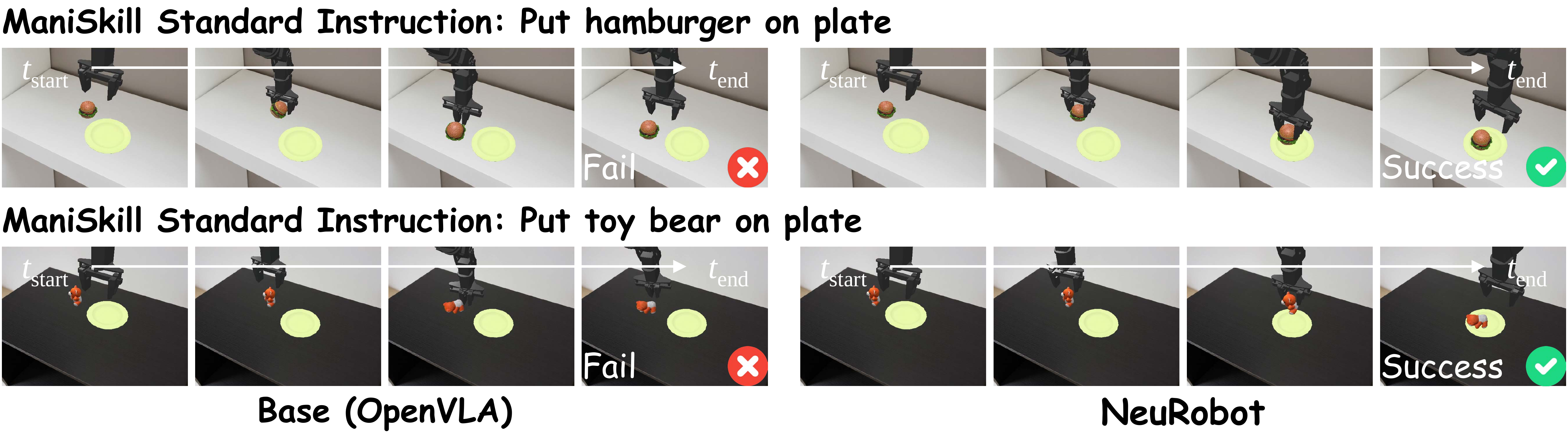}
  \caption{\bffont{Qualitative comparisons between base model (OpenVLA) and NeuRobot on ManiSkill with standard instructions.}}
  \label{fig:comparative_mani_standard_sup}
\end{figure}

\begin{figure}[p]
  \centering
  \includegraphics[width=\linewidth]{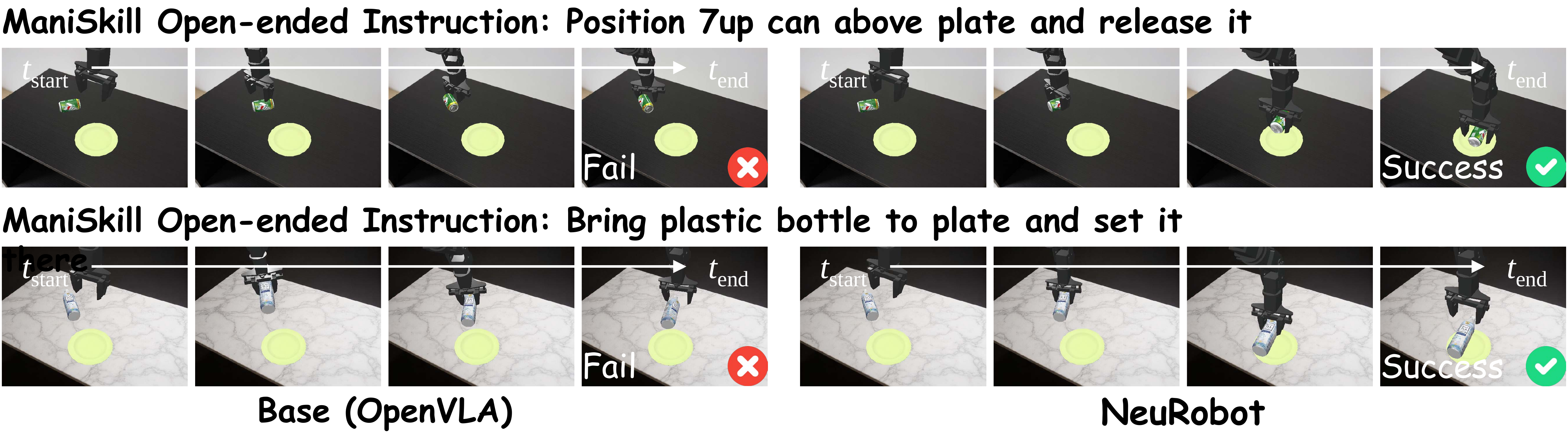}
  \caption{\bffont{Qualitative comparisons between base model (OpenVLA) and NeuRobot on ManiSkill with open-ended instructions.}}
  \label{fig:comparative_mani_openended_sup}
\end{figure}

We provide additional qualitative comparisons between the base and evolved policies on the real robot (Figure \ref{fig:comparative_realworld_sup}) and in the ManiSkill simulation under standard (Figure \ref{fig:comparative_mani_standard_sup}) and open-ended (Figure \ref{fig:comparative_mani_openended_sup}) instructions.
In these examples, the base policies fail to complete the tasks, whereas their evolved counterparts succeed.
Real-robot SFT encourages imitation of verifier-selected successful behaviors, while masked GRPO in simulation favors successful rollouts through group-relative advantages.

\clearpage

% \subsection{Before and After Evolution}

% Figures \ref{fig:comparative_realworld_sup}, \ref{fig:comparative_mani_standard_sup} and \ref{fig:comparative_mani_openended_sup} provide additional comparisons between the base and evolved policies in real-world and simulated environments.
% In these examples, the base policies fail to complete the tasks, whereas their evolved counterparts succeed.
% Real-robot SFT encourages imitation of verifier-selected successful trajectories, while masked GRPO in simulation favors successful rollouts through group-relative advantages derived from verifier-assigned completion rewards.

% \subsection{Comparative Examples}

% \subsubsection{Real-world Scenes}

% failure, now success
% real world (3) + simulation (2 maniskill, 2 oe)

% \subsubsection{Simulation Scenes}

\end{document}